\documentclass[10pt,twocolumn,letterpaper]{article}

\usepackage[pagenumbers]{cvpr}      
\usepackage{amsmath}
\usepackage{algorithm}
\usepackage{algpseudocode}

\usepackage{kotex}

\usepackage{booktabs}
\usepackage{multirow}
\usepackage{colortbl}
\usepackage{tabularx}
\definecolor{oursrow}{RGB}{230,239,250}
\usepackage{xspace}
\newcommand{\ours}{HotSwap-VLM\xspace}

\renewcommand{\paragraph}[1]{\par\noindent\textbf{#1.}}

\newcommand{\cold}{\mathcal{C}}

\definecolor{cvprblue}{rgb}{0.21,0.49,0.74}
\usepackage[pagebackref,breaklinks,colorlinks,allcolors=cvprblue]{hyperref}

\def\confName{CVPR}
\def\confYear{2027}

\title{HotSwap-VLM: Adaptive Token Reactivation via Dynamic Masking for Video-LLMs Under Extreme Compute Budgets}

\author{
  Seunghun Lee\textsuperscript{1,*} \quad
  Junsang Park\textsuperscript{2,*} \quad
  Duhyeon Kim\textsuperscript{1} \quad
  Dahoon Park\textsuperscript{1} \\
  Kyong Hwan Jin\textsuperscript{1} \quad 
  Jaeha Kung\textsuperscript{1,$\dagger$} \\[4pt]
  \textsuperscript{1}Korea University \qquad
  \textsuperscript{2}Daegu Gyeongbuk Institute of Science and Technology (DGIST) \\
  {\tt\small \{lsh000409, kdhluck, manyteacher93, kyong\_jin, jhkung\}@korea.ac.kr} \quad
  {\tt\small jshparksh@dgist.ac.kr}
}

\begin{document}
\maketitle
{\renewcommand{\thefootnote}{}\footnotetext{$^*$Equal contribution. \quad $^\dagger$Corresponding author.}}
\begin{abstract}
Video large language models process a massive number of visual tokens, incurring high prefill costs. 
This can be mitigated by pruning less important visual tokens.
However, existing training-free compression methods suffer from a large accuracy drop:
pre-LLM compression prunes tokens without considering their relevance to the question, while in-LLM compression risks removing important tokens based on unreliable text-to-image attention in early decoder layers. 
In this paper, we propose \textbf{\ours}, a dynamic token masking method that substantially reduces in-LLM computation while keeping a larger pre-LLM token pool under the same compute budget. 
Instead of permanently removing low-attention visual tokens, \ours retains them as cold tokens and re-evaluates their importance for their reactivation as hot tokens.
At each layer, cold tokens are removed from the query to reduce their associated FLOPs, while their contributions are considered via key-value paths.
Also, the hidden states at cold token positions are estimated using the state changes of hot tokens to minimize the accuracy loss.
Across three models and six baselines, \ours achieves the highest benchmark-average accuracy at every budget from 1\% to 10\% of dense prefill FLOPs. 
On LLaVA-Video-7B at an extreme 1\% budget, it retains 87.6\% of dense-model accuracy, whereas the best baseline retains 81.6\%.
At the same budget, \ours achieves a 29.2$\times$ speedup in LLM prefill latency over the dense model on MLVU.

\end{abstract}

\section{Introduction}
\label{sec:intro}

\begin{figure}[t]
    \centering
    \includegraphics[width=\columnwidth]{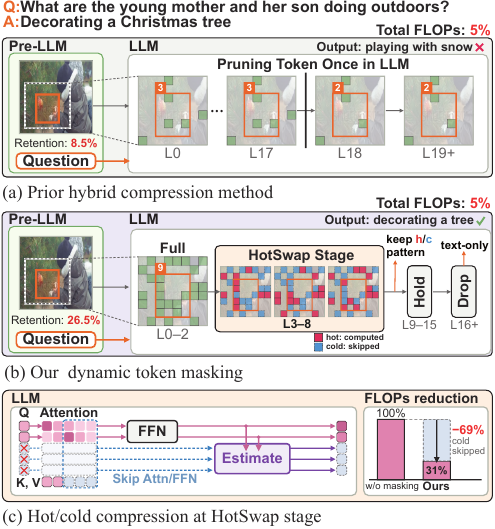}
    \caption{
    \textbf{Prior hybrid compression vs.\ \ours at the same budget} (5\% prefill FLOPs, LLaVA-Video-7B).
    \textbf{(a)} Du~\etal~\cite{du} retain only 8.5\% of visual tokens before the LLM and compress further at L18.
    \textbf{(b)} \ours retains 26.5\% while dynamically selecting a small subset of those tokens.
    \textbf{(c)} Cold tokens skip attention queries and FFN but keep their K/V, and their state changes are estimated from the changes of hot tokens.}
    \label{fig:problem_definition}
\end{figure}

Video large language models (Video-LLMs) support applications ranging from video content analysis~\cite{llavavid,llavaov,qwen25} to interactive visual assistance~\cite{dispider, videollmonline}. 
The acceptable latency of these applications varies with the task, interaction requirements, and available computing resources.
Tighter budgets demand aggressive reductions in inference computation without substantial accuracy loss.
This motivates methods that maintain video understanding accuracy across a wide range of compute budgets, including severely constrained settings. 
Since visual tokens incur substantial prefill computation and memory overhead, several training-free methods reduce this cost through visual token compression.

Prior works apply visual token compression at two stages: between the vision encoder and the LLM (pre-LLM), and within the LLM (in-LLM).
Pre-LLM methods~\cite{visionzip, fastvid, kitoke, gstep} primarily remove question-independent visual redundancy using visual features and token-level statistics, whereas in-LLM methods~\cite{fastv, pyramiddrop, sparsevlm} use text-to-image (t2i) attention to estimate the relevance of visual tokens to the question. 
However, both approaches risk losing important visual information under tight compute budgets. 
Pre-LLM criteria are question-independent and may discard question-relevant evidence.
In-LLM compression must prune at shallow decoder layers to save computation, where t2i attention exhibits positional bias and insufficient sensitivity~\cite{feather, visiondrop, vispruner, twigvlm, du}.
Aggressive pruning with those approaches thus irreversibly removes evidence needed for answering the question throughout the layers.

To address these limitations, hybrid compression methods~\cite{holitom, flashvid, du} combine pre-LLM redundancy reduction with question-conditioned compression inside the LLM. However, their additional t2i attention-based compression occurs at relatively deep layers (L18 in HoliTom~\cite{holitom} and Du~\etal~\cite{du}, and L20 in FlashVID~\cite{flashvid}), limiting its computational savings and requiring aggressive pre-LLM compression under tight budgets.
As illustrated in \cref{fig:problem_definition}(a), Du~\etal~\cite{du} retain only 2--3 tokens in the question-relevant region, resulting in an incorrect answer in the illustrated example.

\begin{figure}[t]
    \centering
    \includegraphics[width=\columnwidth]{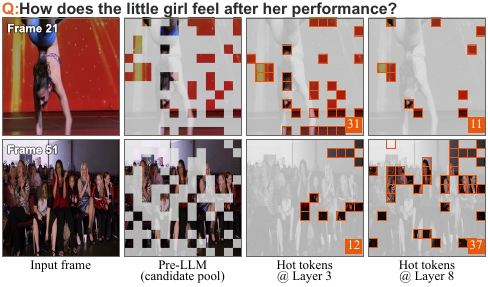}
     \caption{\textbf{\ours re-selects hot tokens across frames and layers} (VideoMME example). From L3 to L8, hot tokens shift from Frame~21 (31$\rightarrow$11) to Frame 51 (12$\rightarrow$37).}
    \label{fig:token_reselection}
\end{figure}

In this work, we propose \textbf{\ours}, a training-free dynamic token masking framework that maintains a larger pre-LLM pool, while aggressively reducing computation by re-selecting a small set of \textit{hot tokens} in early layers (the HotSwap stage in \cref{fig:problem_definition}(b)).
Our method retains visual tokens with low t2i attention scores as \textit{cold tokens} rather than pruning them, \textit{allowing cold tokens to be reactivated as hot tokens}.
Although cold tokens skip attention queries and FFN computation, their keys and values remain accessible to hot and text tokens.
To compensate for missing state updates at cold-token positions, we estimate their states by using the outputs of hot tokens (\cref{fig:problem_definition}(c)). 
Together, the proposed \ours dynamically shifts the focus to question-relevant visual cues across frames (21$\rightarrow$51) and layers (L3$\rightarrow$L8 in Frame~51), as exemplified in \cref{fig:token_reselection}.

The main contributions are summarized below:
\begin{itemize}
    \item \textbf{Multi-stage token compression:} \ours reduces the visual tokens computed in each LLM layer in stages, from the entire pool (Full) to a small hot-token subset (HotSwap and Hold) and then to none (Drop), so it can keep a larger pre-LLM pool than prior methods at the same FLOPs.
    \item \textbf{Dynamic hot-cold token selection:} During the HotSwap stage in \ours, tokens retained at the pre-LLM stage are managed as hot and cold tokens. By dynamically re-selecting hot tokens, we can focus on various token positions related to the text prompt.
    \item \textbf{Token-specific state update:} We estimate the skipped state updates of cold tokens with a ridge regression that predicts each cold token's update from state changes of the hot tokens, without any training.
\end{itemize}

\section{Related Work}
\label{sec:related}

\begin{figure*}[t]
    \centering
    \includegraphics[width=0.95\textwidth]{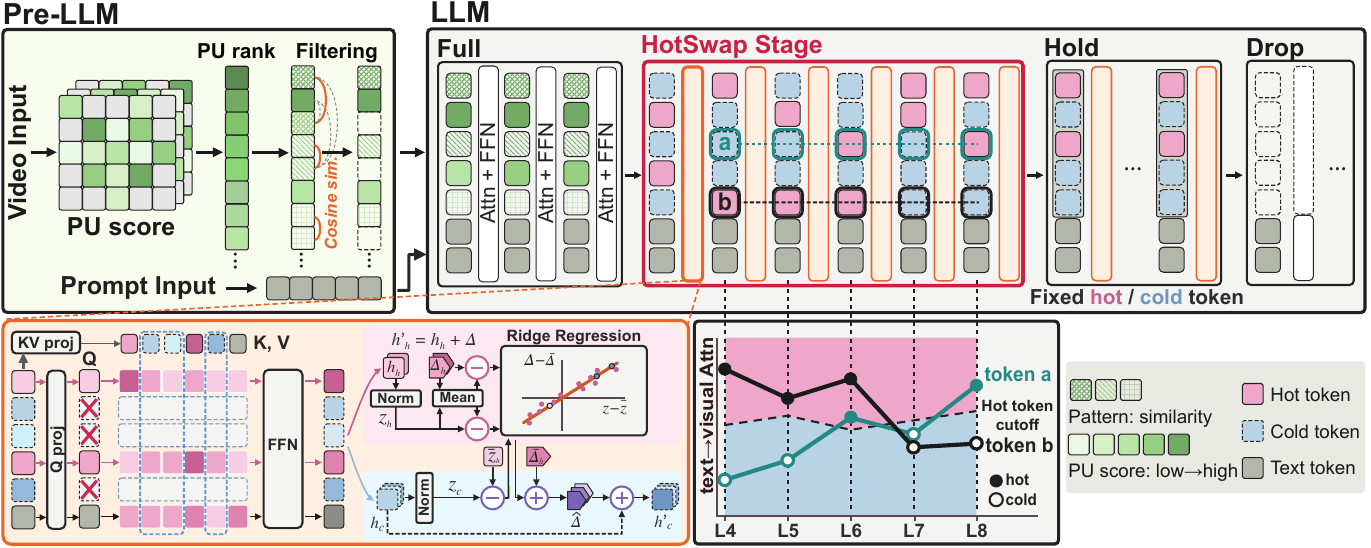}
    \caption{
    \textbf{Overview of \ours.}
We first construct a visual token pool using positional uniqueness (PU) scores and cosine-similarity filtering.
In-LLM compression starts from shallow decoder layers, retaining low-attention visual tokens as cold tokens for potential reactivation in subsequent layers. Cold tokens skip query-side attention and FFN computation while keeping their keys and values accessible to hot visual tokens and text tokens.
    }
    \label{fig:overview}
\end{figure*}

\subsection{Video LLMs}
\label{sec:related_vllm}
Video LLMs, which combine a large language model with a vision encoder, have improved rapidly in video understanding. 
Early models such as VideoChat~\cite{videochat} and Video-LLaMA~\cite{videollama} extended LLMs to video by adding a video-specific module between a pre-trained vision encoder and the LLM.
More recent models (LLaVA-OneVision~\cite{llavaov}, InternVL3~\cite{internvl3}, InternVL3.5~\cite{internvl3.5}, Qwen2.5-VL~\cite{qwen25}, Qwen3-VL~\cite{qwen3}) support single-image, multi-image, and video inputs within one model.
Since these models convert each video frame into visual tokens for the LLM, the number of visual tokens grows with the frame count, hindering efficient inference. 
LLaVA-Video~\cite{llavavid}, LLaVA-OneVision, and Qwen2.5-VL therefore reduce the number of tokens per frame by pooling, interpolation, or patch merging. 
Other models change their architecture to use fewer tokens (NVILA~\cite{nvila}, MiniCPM-V~4.5~\cite{minicpm}, LongVU~\cite{longvu}), but they require additional training. 
Therefore, we focus on training-free visual token compression for existing video LLMs, especially targeting extreme compression to 1--10\% of the prefill FLOPs.

\subsection{Visual Token Compression}
\label{sec:related_compression}
Visual token compression has been applied at two stages: pre-LLM and in-LLM.
Among pre-LLM methods, VisionZip~\cite{visionzip} keeps tokens with high encoder attention and merges the rest, FastVID~\cite{fastvid} selects and merges tokens within temporal segments, and KiToke~\cite{kitoke} compresses tokens by inverse-density sampling.
In-LLM methods prune low-attention visual tokens once in a shallow layer (FastV~\cite{fastv}), progressively over several layers (PyramidDrop~\cite{pyramiddrop}), or adaptively using image-relevant text tokens (SparseVLM~\cite{sparsevlm}).
However, pre-LLM methods select tokens without question context, while in-LLM methods must prune tokens in shallow layers under tight budgets, where attention-based importance is still unreliable~\cite{feather}.

To overcome these limitations, hybrid methods compress tokens at both stages.
HoliTom~\cite{holitom} merges tokens repeated at the same position within segments of similar frames before the LLM, and then merges the half least attended by the last input token into similar tokens.
FlashVID~\cite{flashvid} selects tokens by encoder attention and diversity, merges the rest across frames, and further prunes tokens inside the LLM.
Du~\etal~\cite{du} build a retention pool using encoder attention and similarity, and inside the LLM merge the half with low t2i attention and text similarity into similar tokens.
However, in all three methods, the compression budget is mostly determined at the pre-LLM stage, and in-LLM compression only adds limited token reduction in deep layers.

Since pruning by attention in shallow layers can irreversibly lose informative tokens, token skipping methods keep visual tokens and skip only their computation.
ShortV~\cite{shortv} freezes all visual tokens at selected layers, and Reroute~\cite{reroute} keeps the tokens that existing pruning methods~\cite{fastv,pyramiddrop} would discard as candidates for the next routing layer. 
SwiftVLM~\cite{swiftvlm} merges skipped tokens into groups, computes only one averaged token per group, and adds its change equally to all skipped tokens in the group.
At high compression, however, skipped tokens become the majority: without updates (ShortV, Reroute), most tokens remain stale, and with group-shared updates (SwiftVLM), a few representatives must carry the information of many tokens.
In addition, Reroute excludes skipped tokens from later attention, and SwiftVLM exposes only their group averages as K/V. 
In contrast, \ours retains the K/V of every cold token, re-selects hot tokens at each early layer, and estimates token-specific updates, allowing a predominantly cold visual pool to remain accessible without leaving its states unchanged or relying on group-shared updates.

\section{Method}
\label{sec:method}

\subsection{Overview of \ours}
\label{sec:overview}
As illustrated in \cref{fig:overview}, \ours consists of visual token pool construction at the pre-LLM stage and dynamic token masking inside the LLM. 
Pre-LLM pool construction favors tokens with temporal variation using \textbf{positional uniqueness (PU) scores} and reduces redundancy with cosine-similarity filtering.
Inside the LLM, the token pool is managed through four stages---\textbf{Full, HotSwap, Hold,} and \textbf{Drop}---to reduce computational cost while retaining useful visual information. 
After the Full stage processes all tokens to establish context for selection, the HotSwap stage uses t2i attention scores to select hot tokens for full computation. Cold tokens remain accessible as keys and values and receive lightweight updates derived from hot-token updates. Re-selection allows cold tokens to become hot in later layers based on their relevance to the question. The subsequent Hold stage fixes the hot/cold sets, and the Drop stage removes all visual tokens, further reducing computation and latency. Together, these components accommodate a larger visual pool under the same compute budget while allowing evidence overlooked by early selection to be reconsidered (\cref{sec:exp_analysis}).

\subsection{Pre-LLM Pool Construction}
\label{sec:method_pool}
We construct a visual token pool with a target size of $K$ from the projected visual features (\cref{fig:overview}, top left).
Selection follows a temporal-variation ranking, with a similarity threshold limiting redundancy among retained tokens.
For the feature $\mathbf{x}_{t,p}$ at spatial position $p$ in frame $t$, we define positional uniqueness (PU) as its deviation from the temporal mean at that position:
\begin{equation}
    \operatorname{PU}(t,p) =
    \left\|
        \mathbf{x}_{t,p}
        -
        \frac{1}{T}\sum_{t'=1}^{T}\mathbf{x}_{t',p}
    \right\|_2,
    \label{eq:PU_score}
\end{equation}
where $T$ is the number of frames after visual encoding. 
This criterion prioritizes temporally varying features that potentially preserve visual cues for action recognition and event understanding.
However, high-PU tokens can still carry redundant visual information across positions and frames. Candidates are therefore considered in descending order of PU score and filtered by cosine similarity.
Given the selected set $\mathcal{S}$, candidate $i$ is added only if its similarity to every selected token is below $\tau$:
\begin{equation}
    \operatorname{sim}(\mathbf{x}_i,\mathbf{x}_j)
    =
    \frac{\mathbf{x}_i^\top \mathbf{x}_j}
    {\|\mathbf{x}_i\|_2\,\|\mathbf{x}_j\|_2},
    \qquad
    \max_{j\in\mathcal{S}}
    \operatorname{sim}(\mathbf{x}_i,\mathbf{x}_j)
    < \tau.
    \label{eq:cosine similarity}
\end{equation}

If fewer than $K$ tokens are selected, we gradually increase $\tau$ up to 0.99 and repeat the greedy selection. If the pool remains smaller than $K$, we retain it without further additions, allowing more hot tokens to be processed in subsequent LLM layers within the same compute budget. The supplementary material provides the full procedure and threshold settings (\cref{alg:pre_llm}).

\subsection{Dynamic Token Masking}
\label{sec:method_select}
Let $\mathcal{V}$ denote the pre-LLM visual token pool, with hot and cold subsets $\mathcal{H}$ and $\mathcal{C}$. Text tokens $\mathcal{T}$ undergo full computation throughout all four stages. We omit the layer index below for notational simplicity.

\paragraph{Hot/Cold Token Re-selection}
At each re-selection layer, keys and values are first projected for all retained tokens. 
Text queries then attend to these keys to assess the relevance of every visual token, including those that were cold at the preceding layer (\cref{fig:overview}, bottom left). 
Let $A_{q,i}^{h}$ denote the attention weight from query position $q$ (text) to key position $i$ (image) in head $h$. 
The t2i score of visual token $i$ is the maximum of these weights across text positions and heads:
\begin{equation}
    s_i
    =
    \max_h\,\max_{q\in\mathcal{T}}
    A_{q,i}^{h}.
    \label{eq:t2i_score}
\end{equation}
The top-$k_H$ visual tokens ranked by t2i score form the hot-token set, and the remaining tokens form the cold-token set:
\begin{equation}
    \mathcal{H}
    =
    \operatorname{TopK}_{i\in\mathcal{V}}
    \bigl(s_i,k_H\bigr),
    \qquad
    \mathcal{C}
    =
    \mathcal{V}\setminus\mathcal{H}.
    \label{eq:hot token selection}
\end{equation}
The hot-token budget $k_H$ is determined by the hot-token ratio $\rho$, with adjustments for the computation saved when the pre-LLM pool is smaller than its target size (\cref{sec:supp_pre_llm} in the supplementary).

\paragraph{Attention Access to Cold Tokens}
Once the hot/cold sets are determined, query computation is restricted to hot visual tokens and text tokens, while keys and values remain available from the entire sequence. For each active query, the attention output in head $h$ is
\begin{equation}
    \mathbf{o}_{q}^{h}
    =
    \sum_{j\in\mathcal{V}\cup\mathcal{T}}
    A_{q,j}^{h}\mathbf{v}_{j}^{h},
    \qquad q\in\mathcal{H}\cup\mathcal{T},
    \label{eq:hot_cold_attention}
\end{equation}
where $\mathbf{v}_{j}^{h}$ is the value vector at position $j$, and $A_{q,j}^{h}=0$ for $j>q$ under the causal mask.
Cold-token keys determine how strongly active queries attend to them, while their values supply the visual information aggregated into the attention outputs. Thus, cold tokens can contribute to hot-token and text-token representations even when their own attention updates are skipped (\cref{fig:overview}, bottom left).
The following FFN computation is likewise restricted to hot visual tokens and text tokens. For cold tokens, the combined update skipped by omitting attention and FFN computation is estimated as described in the next subsection.

\subsection{Token-Specific Cold-Token State Updates}
\label{sec:method_update}
Under tight compute budgets, most visual tokens remain cold and skip attention and FFN computation. 
Their hidden states nevertheless continue to be used for computing keys and values at the following layers.
Without proper updates, stale hidden states at cold-token positions will make the subsequent attention and relevance estimates less reliable.
In \ours, we estimate the missing state updates from the state transition observed in hot-token representations.
More specifically, a linear mapping fitted from hot-token input features to the amount of state changes predicts each cold token's update from its own normalized input features (\cref{fig:overview}, bottom left).

Let $\mathbf{h}_i$ and $\mathbf{h}'_i$ denote the hidden states of hot token $i$ before and after the decoder layer. 
The layer-induced change then becomes $\boldsymbol{\Delta}_i=\mathbf{h}'_i-\mathbf{h}_i$, which consists of the attention and FFN contributions:
\[
    \boldsymbol{\Delta}_i
    =
    \mathbf{a}_i
    +
    \operatorname{FFN}\bigl(
        \operatorname{RMSNorm}_{\mathrm{ffn}}
        (\mathbf{h}_i+\mathbf{a}_i)
    \bigr),
\]
where $\mathbf{a}_i$ is the attention output after the output projection.
We use the normalized layer input
$\mathbf{z}_i=\operatorname{RMSNorm}_{\mathrm{attn}}(\mathbf{h}_i)$
to predict this update. Let $\bar{\mathbf{z}}$ and
$\bar{\boldsymbol{\Delta}}$ denote their respective means over hot tokens.
Each observed update can be decomposed into the mean update $\bar{\boldsymbol{\Delta}}$ and a token-specific residual $\boldsymbol{\Delta}_i-\bar{\boldsymbol{\Delta}}$. 
Using the mean alone to update cold tokens would ignore differences in their input features. 
We therefore predict the residual from the feature deviation $\mathbf{z}_i-\bar{\mathbf{z}}$, learning how differences among hot-token inputs relate to differences in their updates. These centered features and update residuals form the regression inputs and targets. We stack their row vectors $(\mathbf{z}_i-\bar{\mathbf{z}})^\top$ and $(\boldsymbol{\Delta}_i-\bar{\boldsymbol{\Delta}})^\top$ into $\mathbf{Z}_0,\mathbf{D}_0\in\mathbb{R}^{k_H\times d}$, where $d$ is the hidden dimension, and fit the mapping by ridge regression:

\begin{equation}
\mathbf{W}^{\star}
=
\underset{\mathbf{W}}{\operatorname{arg\,min}}
\Bigl(
\left\| \mathbf{Z}_0\mathbf{W}-\mathbf{D}_0 \right\|_F^2
+ 
\lambda\left\|\mathbf{W}\right\|_F^2
\Bigr),
\label{eq:ridge_regression}
\end{equation}
where $\lambda>0$ controls the regularization strength. When $k_H<d$, ordinary least squares (OLS) does not uniquely determine the coefficients. 
The $L_2$ penalty yields a unique solution and shrinks coefficients more strongly along feature directions with little variation among hot tokens.

\begin{figure}[t]
  \centering
  \includegraphics[width=\columnwidth]{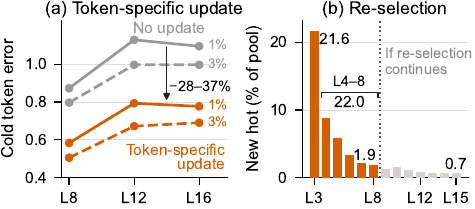}
    \caption{\textbf{Effects of the token-specific update and re-selection} (LLaVA-Video-7B, 3,074 questions).
    \textbf{(a)} Relative $\ell_2$ error of cold-token hidden states against a reference that fully computes every token in the pool, at 1\% (solid) and 3\% (dashed) of the dense prefill FLOPs.
    \textbf{(b)} Fraction of the pool that becomes hot for the first time at each layer, averaged over 1\%, 3\%, and 5\% budgets. Gray bars show the corresponding fractions when re-selection continues beyond L8.}
  \label{fig:method_effects}
\end{figure}

For each cold token with normalized input $\mathbf{z}_c=\operatorname{RMSNorm}_{\mathrm{attn}}(\mathbf{h}_c)$, we add the predicted correction and the mean update to its current hidden state:
\begin{equation}
    \mathbf{h}'_c
    =
    \mathbf{h}_c
    + \bar{\boldsymbol{\Delta}}
    + (\mathbf{W}^{\star})^{\top}
    \left(\mathbf{z}_c-\bar{\mathbf{z}}\right),
    \label{eq:cold_token_update}
\end{equation}
where $\mathbf{h}_c'$ is the updated state of cold tokens.
As shown in \cref{fig:method_effects}(a), the predicted updates bring cold-token states closer to their fully updated counterparts than leaving them unchanged.
The mapping is fitted separately for each input and layer without training, and its cost, less than 0.7\% of dense prefill FLOPs, is included in the reported FLOPs.

\subsection{Stage Schedule in \ours}
\label{sec:method_schedule}
\paragraph{Full Stage}
\label{sec:full stage}
The first three layers (L0--L2) apply attention and FFN operations to all visual and text tokens (\cref{fig:overview}, top right). This provides contextualized representations for the initial hot/cold selection based on t2i attention.

\paragraph{HotSwap Stage}
\label{sec:hotswap stage}
The HotSwap stage (L3--L8) retains the entire visual pool while re-selecting hot tokens at each layer. 
This allows early decisions to be revised as the estimated relevance of visual tokens to the question changes across layers.
The analysis in \cref{fig:method_effects}(b) and \cref{sec:exp_analysis} supports ending re-selection at L8.

\paragraph{Hold Stage}
\label{sec:hold stage}
The Hold stage (L9--L15) fixes the hot/cold sets selected at the end of the HotSwap stage, eliminating further re-selection overhead while maintaining their respective update rules. Hot tokens continue to undergo attention and FFN computation, while cold tokens only retain K/V access and receive token-specific updates.

\paragraph{Drop Stage}
\label{sec:drop stage}
Retaining visual tokens beyond L16 increases computation with only minimal accuracy gains (\cref{tab:supp_exit} in the supplementary). The Drop stage therefore removes visual tokens after a final text-to-visual attention step at L16. This eliminates visual-token computation in subsequent layers, leaving more of the budget available for a larger pre-LLM pool (\cref{tab:supp_exit_flops} in the supplementary).

\begin{table*}[!t]
\centering
\small
\setlength{\tabcolsep}{3.5pt}
\resizebox{0.9\textwidth}{!}{%
\begin{tabular}{l|cccc|cc|cccc|cc}
\toprule
\multirow{2}{*}{Method} & \multicolumn{4}{c}{10\% prefill FLOPs} & \multicolumn{2}{c|}{Avg.} & \multicolumn{4}{c}{5\% prefill FLOPs} & \multicolumn{2}{c}{Avg.} \\
 & MVB & MLVU & VMME & LVB & Score & \% & MVB & MLVU & VMME & LVB & Score & \% \\
\midrule
VisionZip~\cite{visionzip}$^\ddagger$ & 55.25 & 65.04 & 60.26 & 55.35 & 58.98 & 93.0\% & 48.15 & 60.81 & 55.67 & 51.23 & 53.97 & 85.1\% \\
FastVID~\cite{fastvid}$^\ddagger$ & 56.88 & 65.64 & 61.26 & 55.42 & 59.80 & 94.3\% & 53.80 & 62.93 & 58.37 & 52.21 & 56.83 & 89.6\% \\
HoliTom~\cite{holitom} & \textbf{57.08} & 66.47 & \textbf{62.11} & 55.65 & \underline{60.33} & \underline{95.2\%} & \underline{55.35} & 63.02 & 59.19 & 53.63 & 57.80 & 91.2\% \\
FlashVID~\cite{flashvid}$^\ddagger$ & 55.40 & 67.30 & 60.96 & \textbf{56.47} & 60.03 & 94.7\% & 54.52 & 65.82 & 59.59 & 55.20 & \underline{58.78} & \underline{92.7\%} \\
Du~\etal~\cite{du} & 56.02 & \textbf{68.45} & 60.96 & 55.72 & 60.29 & 95.1\% & 53.95 & \underline{66.61} & \underline{59.89} & 54.15 & 58.65 & 92.5\% \\
KiToke~\cite{kitoke} & \textbf{57.08} & 66.78 & 59.84 & \underline{56.35} & 60.01 & 94.7\% & 54.96 & 65.69 & 58.18 & \underline{55.71} & 58.64 & 92.5\% \\
\rowcolor{oursrow} \textbf{\ours (Ours)} & \underline{56.90} & \underline{68.26} & \underline{61.59} & 56.02 & \textbf{60.69} & \textbf{95.7\%} & \textbf{56.15} & \textbf{67.66} & \textbf{61.15} & \textbf{55.80} & \textbf{60.19} & \textbf{95.0\%} \\
\midrule
\multirow{2}{*}{Method} & \multicolumn{4}{c}{3\% prefill FLOPs} & \multicolumn{2}{c|}{Avg.} & \multicolumn{4}{c}{1\% prefill FLOPs} & \multicolumn{2}{c}{Avg.} \\
 & MVB & MLVU & VMME & LVB & Score & \% & MVB & MLVU & VMME & LVB & Score & \% \\
\midrule
VisionZip$^\ddagger$ & 44.12 & 55.70 & 51.67 & 47.27 & 49.69 & 78.4\% & 42.30 & 53.17 & 47.41 & 45.33 & 47.05 & 74.2\% \\
FastVID$^\ddagger$ & 50.05 & 59.89 & 56.59 & 51.68 & 54.55 & 86.1\% & 42.62 & 51.61 & 47.44 & 44.95 & 46.66 & 73.6\% \\
HoliTom & 50.02 & 59.06 & 55.67 & 50.41 & 53.79 & 84.9\% & 42.65 & 51.66 & 47.96 & 44.88 & 46.79 & 73.8\% \\
FlashVID$^\ddagger$ & 50.95 & 63.20 & 57.44 & 52.43 & 56.01 & 88.3\% & 41.52 & 51.93 & 46.11 & 44.80 & 46.09 & 72.7\% \\
Du~\etal & 49.98 & \underline{64.03} & \underline{57.81} & 51.98 & 55.95 & 88.3\% & 44.55 & 55.98 & 50.85 & 46.52 & 49.48 & 78.0\% \\
KiToke & \underline{52.60} & 63.82 & 56.64 & \underline{53.73} & \underline{56.70} & \underline{89.4\%} & \underline{47.91} & \underline{57.76} & \underline{51.56} & \underline{49.68} & \underline{51.73} & \underline{81.6\%} \\
\rowcolor{oursrow} \textbf{\ours (Ours)} & \textbf{54.12} & \textbf{66.79} & \textbf{60.52} & \textbf{54.90} & \textbf{59.08} & \textbf{93.2\%} & \textbf{51.62} & \textbf{62.88} & \textbf{55.85} & \textbf{51.68} & \textbf{55.51} & \textbf{87.6\%} \\
\midrule
Dense & \multicolumn{12}{c}{MVBench 60.38, MLVU 70.10, VideoMME 64.15, LVB 58.94, Average 63.39} \\
\bottomrule
\end{tabular}}
\caption{\textbf{Comparison with training-free token compression methods on LLaVA-Video-7B.} \textbf{Bold} and \underline{underlined} denote the best and second-best results under each prefill FLOPs ratio. $^\ddagger$These methods set their budget per frame in their official settings, so we use the closest available setting; their FLOPs range from 6\% below to 44\% above ours. The FLOPs of all other baselines differ from ours by at most 1.1\%. In all tables, \% denotes average accuracy relative to the dense model.}
\label{tab:main}
\end{table*}

\section{Experiments}
\label{sec:exp}
\subsection{Experimental Settings}
\label{sec:exp_setup}
\paragraph{Datasets}
We evaluate our method on four representative video benchmarks: MVBench~\cite{mvbench}, MLVU~\cite{mlvu}, VideoMME~\cite{videomme}, and LongVideoBench~\cite{longvideobench}. 
These datasets range from a few seconds to two hours and cover complex scenes and tasks, enabling evaluation in diverse settings.
\paragraph{Baselines}
We compare \ours with six training-free token compression methods described in \cref{sec:related_compression}: the pre-LLM methods VisionZip~\cite{visionzip}, FastVID~\cite{fastvid}, and KiToke~\cite{kitoke}, and the hybrid methods HoliTom~\cite{holitom}, FlashVID~\cite{flashvid}, and Du~\etal~\cite{du}, which compress once more inside the LLM.
In-LLM-only methods~\cite{fastv,pyramiddrop,sparsevlm} and token skipping methods~\cite{shortv,reroute,swiftvlm} compute all visual tokens before their first compression layer, so they cannot reach the 1\% and 3\% budgets in their original settings.
We compare them at the budgets they can reach in the supplementary (\cref{tab:supp_inllm}). Despite using four to five times the FLOPs of \ours at the 10\% budget, FastV, PyramidDrop, and ShortV at their default settings achieve at most 1.3 points higher average accuracy.

\paragraph{Inference Cost Estimation}
We measure computational cost as the number of FLOPs spent on visual tokens during LLM prefill, relative to the dense model. 
Our FLOPs calculation includes the key/value projection of cold tokens and the cost of the token-specific update for fair comparison. 
We compare at budgets of 1\%, 3\%, 5\%, and 10\%, and adjust the compression ratio of each baseline to match our FLOPs.
Most baselines are matched to within 2.4\% of our FLOPs.
VisionZip, FastVID, and FlashVID set their budget per frame in their official settings, so their FLOPs cannot be matched exactly.
For these methods, we use the closest setting and mark it with $^\ddagger$ in the tables.

\paragraph{Implementation Details}
We use LLaVA-Video-7B~\cite{llavavid} as the main model and also evaluate LLaVA-OneVision-7B~\cite{llavaov} and Qwen2.5-VL-7B~\cite{qwen25} to assess generalization.
MVBench videos are sampled at 1 fps; the other datasets are sampled uniformly up to 64 frames for LLaVA-Video-7B and Qwen2.5-VL-7B, and up to 32 frames for LLaVA-OneVision-7B.
We use the official code and settings for VisionZip, FastVID, HoliTom, and FlashVID, and reimplement KiToke and Du~\etal following their papers, as they have no official code; KiToke results are averaged over five random seeds because it samples tokens stochastically.
Our method is applied at the same layers in all three models.
The initial similarity threshold $\tau$ is 0.8, except 0.6 for Qwen2.5-VL, whose visual tokens are less similar to one another (\cref{tab:supp_tokensim} in the supplementary).
The hot token ratio $\rho$ is set to 0.15, 0.20, 0.30, and 0.30 at budgets of 1\%, 3\%, 5\%, and 10\%, and the ridge penalty $\lambda$ is set to the mean eigenvalue of the centered hot-input Gram matrix for all models and budgets (\cref{sec:supp_ridge}).
Results show limited sensitivity to these settings within the ranges tested in the supplementary (\cref{sec:supp_sens}).
All accuracy evaluations use LMMs-Eval~\cite{lmmseval} on a single NVIDIA B200 GPU (batch size 1).
\subsection{Main Results}
\label{sec:exp_main}
\paragraph{Results on LLaVA-Video}
\Cref{tab:main} compares \ours with the baselines on LLaVA-Video-7B at 1--10\% prefill FLOPs. 
\ours achieves the highest four-benchmark average accuracy at every budget.
Notably, \ours at 3\% exceeds every baseline at 5\%, i.e., with 40\% less compute.
At 10\%, \ours is comparable to the strongest baselines, and its advantage grows as the budget tightens: the gap to the best baseline widens from 0.36 points at 10\% to 3.78 points at 1\%.
Since the hybrid baselines compress inside the LLM only at deep layers, they cannot keep a large token pool before the LLM under tight budgets. 
At 5\%, Du~\etal retain only 8.5\% of the visual tokens before the LLM, whereas \ours retains 26.5\% (\cref{fig:problem_definition}).
Unlike these hybrid baselines, \ours reduces computation from shallow layers, allowing a larger pre-LLM pool under the same compute budget.

\paragraph{Different Backbones}
We also compare \ours on two models with different architectures, Qwen2.5-VL-7B (\cref{tab:qwen}) and LLaVA-OneVision-7B (\cref{tab:ov} in the supplementary).
We keep the hot token ratios of LLaVA-Video and change only $\tau$ for Qwen2.5-VL.
The same trends hold on both models: \ours achieves the highest average accuracy at every budget, and the gap to the best baseline widens as the budget tightens.
On Qwen2.5-VL, \ours at 3\% again exceeds every baseline at 5\%.
LLaVA-OneVision loses less accuracy under compression, so we additionally evaluate a 0.5\% budget: \ours is the most accurate on every benchmark at 5\% and below, and at 0.5\% it still exceeds every baseline at 1\%.
\begin{table*}[!t]
\centering
\small
\setlength{\tabcolsep}{3.5pt}
\resizebox{0.9\textwidth}{!}{%
\begin{tabular}{l|cccc|cc|cccc|cc}
\toprule
\multirow{2}{*}{Method} & \multicolumn{4}{c}{10\% prefill FLOPs} & \multicolumn{2}{c|}{Avg.} & \multicolumn{4}{c}{5\% prefill FLOPs} & \multicolumn{2}{c}{Avg.} \\
 & MVB & MLVU & VMME & LVB & Score & \% & MVB & MLVU & VMME & LVB & Score & \% \\
\midrule
VisionZip~\cite{visionzip} & 56.55 & 60.21 & 58.26 & 51.08 & 56.52 & 91.3\% & 53.83 & 58.23 & 55.44 & 49.07 & 54.14 & 87.5\% \\
FastVID~\cite{fastvid}$^\ddagger$ & 56.98 & 60.21 & 56.96 & 51.16 & 56.33 & 91.0\% & 53.25 & 58.60 & 55.15 & 51.01 & 54.50 & 88.0\% \\
HoliTom~\cite{holitom} & \underline{58.30} & 61.13 & 58.59 & 53.70 & \underline{57.93} & \underline{93.6\%} & \underline{56.17} & 59.61 & \underline{57.18} & 51.76 & \underline{56.18} & \underline{90.8\%} \\
FlashVID~\cite{flashvid}$^\ddagger$ & 57.52 & 60.86 & \textbf{58.96} & 53.85 & 57.80 & 93.4\% & 54.58 & 59.89 & 56.74 & 51.08 & 55.57 & 89.8\% \\
Du~\etal~\cite{du} & 56.77 & \underline{61.82} & 57.74 & \underline{54.60} & 57.73 & 93.3\% & 53.77 & \underline{60.44} & 55.74 & \underline{52.95} & 55.73 & 90.0\% \\
KiToke~\cite{kitoke} & 56.88 & 60.76 & 55.07 & 53.18 & 56.47 & 91.2\% & 55.31 & 58.79 & 53.16 & 52.67 & 54.98 & 88.8\% \\
\rowcolor{oursrow} \textbf{\ours (Ours)} & \textbf{58.85} & \textbf{63.48} & \underline{58.89} & \textbf{55.35} & \textbf{59.14} & \textbf{95.5\%} & \textbf{57.88} & \textbf{62.79} & \textbf{57.85} & \textbf{53.93} & \textbf{58.11} & \textbf{93.9\%} \\
\midrule
\multirow{2}{*}{Method} & \multicolumn{4}{c}{3\% prefill FLOPs} & \multicolumn{2}{c|}{Avg.} & \multicolumn{4}{c}{1\% prefill FLOPs} & \multicolumn{2}{c}{Avg.} \\
 & MVB & MLVU & VMME & LVB & Score & \% & MVB & MLVU & VMME & LVB & Score & \% \\
\midrule
VisionZip & 50.55 & 57.04 & 53.81 & 47.79 & 52.30 & 84.5\% & 44.12 & 49.26 & 46.22 & 43.16 & 45.69 & 73.8\% \\
FastVID$^\ddagger$ & 49.60 & 57.36 & 52.74 & 48.32 & 52.01 & 84.0\% & 44.50 & 52.44 & 47.93 & 45.10 & 47.49 & 76.7\% \\
HoliTom & 53.25 & 57.50 & \underline{55.63} & 50.56 & \underline{54.23} & \underline{87.6\%} & 48.92 & 52.35 & 49.04 & 47.27 & 49.39 & 79.8\% \\
FlashVID$^\ddagger$ & 51.83 & 58.42 & 54.70 & 49.51 & 53.62 & 86.6\% & 46.65 & 52.07 & \underline{49.82} & 45.10 & 48.41 & 78.2\% \\
Du~\etal & 50.48 & \underline{58.92} & 53.59 & 50.86 & 53.46 & 86.4\% & 46.10 & 53.77 & 49.00 & 46.75 & 48.91 & 79.0\% \\
KiToke & \underline{53.64} & 57.57 & 52.15 & \underline{51.38} & 53.69 & 86.7\% & \underline{49.56} & \underline{54.85} & 49.67 & \underline{47.72} & \underline{50.45} & \underline{81.5\%} \\
\rowcolor{oursrow} \textbf{\ours (Ours)} & \textbf{56.33} & \textbf{61.32} & \textbf{56.11} & \textbf{53.63} & \textbf{56.84} & \textbf{91.8\%} & \textbf{53.62} & \textbf{58.23} & \textbf{52.67} & \textbf{49.14} & \textbf{53.42} & \textbf{86.3\%} \\
\midrule
Dense & \multicolumn{12}{c}{MVBench 62.70, MLVU 64.50, VideoMME 62.29, LVB 58.12, Average 61.90} \\
\bottomrule
\end{tabular}}
\caption{\textbf{Comparison with training-free token compression methods on Qwen2.5-VL-7B.} \textbf{Bold} and \underline{underlined} denote the best and second-best results under each prefill FLOPs ratio. $^\ddagger$These methods set their budget per frame in their official settings, preventing exact FLOPs matching. We therefore use the closest available settings; their FLOPs range from 3\% below to 33\% above ours. The FLOPs of all other baselines differ from ours by at most 2.1\%.}
\label{tab:qwen}
\end{table*}

\begin{figure}[t]
  \centering
  \includegraphics[width=\columnwidth]{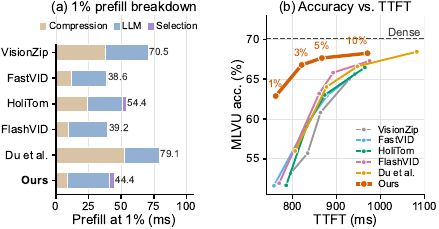}
  \caption{\textbf{Inference efficiency comparison.} All methods are evaluated on MLVU with LLaVA-Video-7B on an RTX 4090 in eager mode.
  \textbf{(a)} Prefill latency breakdown at the 1\% budget: pre-LLM compression, LLM computation, and in-LLM token selection.
  \textbf{(b)} Accuracy vs.\ TTFT. Each line connects the 1\%, 3\%, 5\%, and 10\% prefill FLOPs budgets of one method.}
  \label{fig:pareto}
  \end{figure}

\paragraph{Latency}
\label{sec:exp_latency}
We measure latency on an NVIDIA RTX 4090, where limited compute makes token compression most beneficial (\cref{tab:latency}; 1\% prefill FLOPs, MLVU).
KiToke is excluded because the latency of our reimplementation does not represent the original method.
Prefill covers compression after the projector, the LLM layers, and token selection inside the LLM.
TTFT additionally includes the vision encoder.
\ours makes prefill 29.2$\times$ faster than the dense model, with the lowest compression overhead among all methods and only 3.7 ms for re-selection and the update (\cref{fig:pareto}(a)).
Since the vision encoder dominates TTFT, all methods reach a similar TTFT, yet the baselines retain only 73.6--79.9\% of the dense MLVU accuracy versus 89.7\% for \ours and need at least 13\% higher TTFT to match it (\cref{fig:pareto}(b)).
On B200, all methods again achieve a similar TTFT, and the baselines still require higher TTFT to match our accuracy (\cref{fig:supp_pareto_b200} in the supplementary).
\begin{table}[t]
\centering
\small
\setlength{\tabcolsep}{6pt}
\resizebox{\columnwidth}{!}{%
\begin{tabular}{l|cc|c}
\toprule
Method & Prefill & TTFT & Score \\
\midrule
Dense & 1298.9 & 2121.1 & 70.10 \\
\midrule
VisionZip & 70.5 (18.4$\times$) & 795.4 (2.67$\times$) & 53.17 \\
FastVID & 38.6 (33.6$\times$) & 757.5 (2.80$\times$) & 51.61 \\
HoliTom & 54.4 (23.9$\times$) & 785.5 (2.70$\times$) & 51.66 \\
FlashVID & 39.2 (33.2$\times$) & 769.5 (2.76$\times$) & 51.93 \\
Du~\etal & 79.1 (16.4$\times$) & 805.9 (2.63$\times$) & 55.98 \\
\rowcolor{oursrow} \textbf{\ours (Ours)} & 44.4 (29.2$\times$) & 761.6 (2.79$\times$) & \textbf{62.88} \\
\bottomrule
\end{tabular}}
\caption{\textbf{Latency at a 1\% prefill FLOPs ratio.} LLaVA-Video-7B is evaluated on MLVU on an RTX 4090 in eager mode. Prefill and TTFT are reported in ms, with speedups over the dense model in parentheses. Score denotes MLVU accuracy.}
\label{tab:latency}
\end{table}

\subsection{Ablation}
\label{sec:exp_ablation}
All ablations are performed on LLaVA-Video-7B at the prefill FLOPs of the final configuration.
\paragraph{Component Analysis}
\Cref{tab:components} ablates three components of \ours that keep cold tokens useful: K/V access, re-selection, and the token-specific update.
With all three off, cold tokens are simply pruned (first row). 
The full configuration improves accuracy over this pruning baseline by 3.25/2.94 points at the 1\%/3\% budgets.
Removing re-selection, K/V access, or the token-specific update from this configuration reduces accuracy by 1.39/1.46, 1.47/0.99, and 0.95/1.96 points, respectively.
Note that keeping cold tokens visible is not sufficient by itself, since K/V access alone is no better than pruning at 3\%.
Finally, selecting hot tokens at random lowers the accuracy by about 2 points, showing that question-aware re-selection matters.

\paragraph{Cold-Token Update Strategies}
\Cref{tab:abl_update} compares the token-specific update with the update rules of prior token skipping methods.
All rows use our pipeline with K/V access and re-selection, and only the update rule is replaced. 
Prior methods either leave skipped tokens unchanged~\cite{shortv,reroute} or add the change of each group's averaged token to all tokens in the group~\cite{swiftvlm}. 
In our pipeline, the group-shared update brings no gain over leaving cold tokens unchanged at any budget.
In contrast, the token-specific update predicts the change of each cold token from its own input, and it outperforms the update rules of prior work by 0.95--2.21 points across the three budgets.

\paragraph{Pre-LLM Pool}
At the same FLOPs, replacing the PU score with a random score lowers the average accuracy by 2.49/1.65 points (1\%/3\%), and replacing it with the encoder attention used by VisionZip and FlashVID lowers it by 0.85/0.78 points.
Turning off redundancy removal lowers it by 0.69/0.55 points (\cref{tab:supp_pool} in the supplementary).
\paragraph{In-LLM Stage}
To evaluate the contribution of our in-LLM compression method, we keep the pre-LLM pool unchanged and replace our hot/cold compression with FastV, SparseVLM, or PyramidDrop, matching the FLOPs at each budget. 
\ours consistently outperforms all three variants by at least 7.5 points in average accuracy at the 1\% and 3\% budgets (\cref{tab:abl_inllm} in the supplementary).
Pruning the same pool in shallow layers falls below even the strongest baseline, so a larger pool helps when its tokens are kept as cold rather than pruned.
\begin{table}[t]
\centering
\footnotesize
\setlength{\tabcolsep}{10pt}
\resizebox{\columnwidth}{!}{%
\begin{tabular}{ccc|cc|cc}
\toprule
\multirow{2}{*}{K/V} & \multirow{2}{*}{Re-sel.} & \multirow{2}{*}{Update} & \multicolumn{2}{c|}{Avg. (1\%)} & \multicolumn{2}{c}{Avg. (3\%)} \\
 & & & Score & \% & Score & \% \\
\midrule
 &  &  & 52.26 & 82.4\% & 56.14 & 88.6\% \\
 & \checkmark &  & 53.77 & 84.8\% & 57.71 & 91.0\% \\
 & \checkmark & \checkmark & 54.04 & 85.3\% & 58.09 & 91.6\% \\
\checkmark &  &  & 53.29 & 84.1\% & 55.57 & 87.7\% \\
\checkmark & \checkmark &  & 54.56 & 86.1\% & 57.12 & 90.1\% \\
\checkmark &  & \checkmark & 54.12 & 85.4\% & 57.62 & 90.9\% \\
\rowcolor{oursrow} \checkmark & \checkmark & \checkmark & \textbf{55.51} & \textbf{87.6\%} & \textbf{59.08} & \textbf{93.2\%} \\
\midrule
\multicolumn{3}{c|}{\ours{} w/ random hot} & 53.56 & 84.5\% & 57.04 & 90.0\% \\
\bottomrule
\end{tabular}}
\caption{\textbf{Component analysis} (LLaVA-Video-7B, four-benchmark average). K/V lets hot and text tokens attend to cold tokens, which are otherwise invisible; Re-sel.\ re-selects hot tokens in layers 3--8; and Update applies the token-specific state update. Random selects hot tokens at random instead of by t2i score.}
\label{tab:components}
\end{table}

\begin{table}[t]
\centering
\footnotesize
\setlength{\tabcolsep}{3pt}
\resizebox{\columnwidth}{!}{%
\begin{tabular}{l|cc|cc|cc}
\toprule
\multirow{2}{*}{Update} & \multicolumn{2}{c|}{Avg. (1\%)} & \multicolumn{2}{c|}{Avg. (3\%)} & \multicolumn{2}{c}{Avg. (5\%)} \\
 & Score & \% & Score & \% & Score & \% \\
\midrule
None & 54.56 & 86.1\% & 57.12 & 90.1\% & 58.80 & 92.8\% \\
Group-shared & 54.55 & 86.1\% & 56.87 & 89.7\% & 58.48 & 92.3\% \\
\rowcolor{oursrow} \textbf{Token-specific (Ours)} & \textbf{55.51} & \textbf{87.6\%} & \textbf{59.08} & \textbf{93.2\%} & \textbf{60.19} & \textbf{95.0\%} \\
\bottomrule
\end{tabular}}
\caption{\textbf{Ablation on cold-token update rule} (LLaVA-Video-7B). All variants share the same pool and hot/cold selection and differ only in how cold tokens are updated. `None' leaves cold tokens without updates, as in ShortV and Reroute. `Group-shared' clusters the cold tokens into 16 groups at each layer, merges each group into a single averaged token, passes it through the layer, and adds its change to all cold tokens in that group, as in SwiftVLM.}
\label{tab:abl_update}
\end{table}

\subsection{Analysis of Design Choices}
\label{sec:exp_analysis}
This section shows why the components of \ours help, using detailed analysis inside the model (LLaVA-Video-7B, 3,074 questions from MLVU/VideoMME short).

\paragraph{Effect of Token-Specific Update}
We measure the relative $\ell_2$ error of hot and cold token states against a reference that fully computes all visual tokens in the pool, with and without the token-specific update.
With the update on, the hidden-state error at layers 8--16 decreases by 28--33\%/31--37\% for cold tokens and by 19--25\%/27--30\% for hot tokens (1\%/3\%; \cref{fig:method_effects}(a)). 
In contrast, the group-shared update reduces the cold-token error by at most 15\%/7\%, and at 3\% it even increases the error at most layers.
The deviation of the t2i attention distribution from that without hot/cold compression at layers 8--15 also falls by 14--29\%, whereas the group-shared update increases it at several layers.

\paragraph{Re-selection in Layers 3--8}
We examine how re-selection revises the initial hot-token set and how long these revisions remain beneficial.
The hot-token set changes by 31--47\% per layer over layers 4--8, and about half of the hot tokens at layer 8 (51\%/50\% at 1\%/3\%) were cold at layer 3.
Moreover, 22.0\% of the pool becomes hot for the first time over layers 4--8, comparable to the 21.6\% selected at layer 3 (\cref{fig:method_effects}(b)).
These newly selected tokens would miss attention and FFN computation if the hot set were fixed at layer 3, despite their higher relevance rankings in later layers.
Re-selection enables full computation for these tokens, and removing it lowers accuracy (\cref{tab:components}), supporting the benefit of revising early selection decisions.
Beyond L8, however, few tokens become hot for the first time (gray bars in \cref{fig:method_effects}(b)), and continuing re-selection does not improve accuracy (\cref{fig:supp_sens} in the supplementary). We therefore end re-selection at L8.
\section{Conclusion}
\label{sec:conclusion}

We presented \ours, a training-free dynamic token masking method for Video-LLMs under tight compute budgets. 
\ours keeps early token selection revisable: masked visual tokens remain accessible through their keys and values and can be reactivated based on their relevance to the question in later layers.
Because only the activated tokens are computed, a larger pre-LLM pool fits within the same prefill FLOPs, and a ridge regression fitted to the hot tokens of each input recovers the states at the masked positions. 
On three Video-LLMs, the margin of \ours over the best baseline grows as the budget tightens from 10\% to 1\%, and on LLaVA-Video-7B and Qwen2.5-VL-7B it surpasses every baseline at 5\% while using only 3\%.

\section*{LLM Usage Statement}
The authors take full responsibility for all content. LLM-based assistants (ChatGPT and Claude) were used to draft and edit text, code, and experiment scripts, which the authors reviewed and approved, and to refine author-written related work, figures, and research claims; they were not used for data. The manuscript was also given to these assistants for reviewer-style feedback.

{
    \small
    \bibliographystyle{ieeenat_fullname}
    \bibliography{main}

\begin{thebibliography}{35}
\providecommand{\natexlab}[1]{#1}
\providecommand{\url}[1]{\texttt{#1}}
\expandafter\ifx\csname urlstyle\endcsname\relax
  \providecommand{\doi}[1]{doi: #1}\else
  \providecommand{\doi}{doi: \begingroup \urlstyle{rm}\Url}\fi

\bibitem[Bai et~al.(2025{\natexlab{a}})Bai, Cai, Chen, Chen, Chen, Cheng, Deng, Ding, Gao, Ge, et~al.]{qwen3}
Shuai Bai, Yuxuan Cai, Ruizhe Chen, Keqin Chen, Xionghui Chen, Zesen Cheng, Lianghao Deng, Wei Ding, Chang Gao, Chunjiang Ge, et~al.
\newblock {Qwen3-VL} technical report.
\newblock \emph{arXiv preprint arXiv:2511.21631}, 2025{\natexlab{a}}.

\bibitem[Bai et~al.(2025{\natexlab{b}})Bai, Chen, Liu, Wang, Ge, Song, Dang, Wang, Wang, Tang, et~al.]{qwen25}
Shuai Bai, Keqin Chen, Xuejing Liu, Jialin Wang, Wenbin Ge, Sibo Song, Kai Dang, Peng Wang, Shijie Wang, Jun Tang, et~al.
\newblock {Qwen2.5-VL} technical report.
\newblock \emph{arXiv preprint arXiv:2502.13923}, 2025{\natexlab{b}}.

\bibitem[Chen et~al.(2024{\natexlab{a}})Chen, Lv, Wu, Lin, Song, Gao, Liu, Gao, Mao, and Shou]{videollmonline}
Joya Chen, Zhaoyang Lv, Shiwei Wu, Kevin~Qinghong Lin, Chenan Song, Difei Gao, Jia-Wei Liu, Ziteng Gao, Dongxing Mao, and Mike~Zheng Shou.
\newblock {VideoLLM-online}: Online video large language model for streaming video.
\newblock In \emph{Proceedings of the IEEE/CVF Conference on Computer Vision and Pattern Recognition (CVPR)}, pages 18407--18418, 2024{\natexlab{a}}.

\bibitem[Chen et~al.(2024{\natexlab{b}})Chen, Zhao, Liu, Bai, Lin, Zhou, and Chang]{fastv}
Liang Chen, Haozhe Zhao, Tianyu Liu, Shuai Bai, Junyang Lin, Chang Zhou, and Baobao Chang.
\newblock An image is worth 1/2 tokens after layer 2: Plug-and-play inference acceleration for large vision-language models.
\newblock In \emph{Proceedings of the European Conference on Computer Vision (ECCV)}, pages 19--35, 2024{\natexlab{b}}.

\bibitem[Du et~al.(2026)Du, Xue, Li, Dai, and Lu]{du}
Junhao Du, Jialong Xue, Anqi Li, Jincheng Dai, and Guo Lu.
\newblock Unified spatiotemporal token compression for {Video-LLMs} at ultra-low retention.
\newblock In \emph{Proceedings of the IEEE/CVF Conference on Computer Vision and Pattern Recognition (CVPR)}, pages 17661--17671, 2026.

\bibitem[Endo et~al.(2025)Endo, Wang, and Yeung-Levy]{feather}
Mark Endo, Xiaohan Wang, and Serena Yeung-Levy.
\newblock Feather the throttle: Revisiting visual token pruning for vision-language model acceleration.
\newblock In \emph{Proceedings of the IEEE/CVF International Conference on Computer Vision (ICCV)}, pages 22826--22835, 2025.

\bibitem[Fan et~al.(2026)Fan, Chen, Xing, Li, Jiang, and Tian]{flashvid}
Ziyang Fan, Keyu Chen, Ruilong Xing, Yulin Li, Li Jiang, and Zhuotao Tian.
\newblock {FlashVID}: Efficient video large language models via training-free tree-based spatiotemporal token merging.
\newblock In \emph{Proceedings of the International Conference on Learning Representations (ICLR)}, 2026.

\bibitem[Fu et~al.(2025)Fu, Dai, Luo, Li, Ren, Zhang, Wang, Zhou, Shen, Zhang, et~al.]{videomme}
Chaoyou Fu, Yuhan Dai, Yongdong Luo, Lei Li, Shuhuai Ren, Renrui Zhang, Zihan Wang, Chenyu Zhou, Yunhang Shen, Mengdan Zhang, et~al.
\newblock {Video-MME}: The first-ever comprehensive evaluation benchmark of multi-modal {LLMs} in video analysis.
\newblock In \emph{Proceedings of the IEEE/CVF Conference on Computer Vision and Pattern Recognition (CVPR)}, pages 24108--24118, 2025.

\bibitem[Huang and Li(2026)]{kitoke}
Haifeng Huang and Yang Li.
\newblock {KiToke}: Kernel-based interval-aware token compression for video large language models.
\newblock \emph{arXiv preprint arXiv:2604.03414v1}, 2026.

\bibitem[Li et~al.(2025{\natexlab{a}})Li, Zhang, Guo, Zhang, Li, Zhang, Zhang, Zhang, Li, Liu, et~al.]{llavaov}
Bo Li, Yuanhan Zhang, Dong Guo, Renrui Zhang, Feng Li, Hao Zhang, Kaichen Zhang, Peiyuan Zhang, Yanwei Li, Ziwei Liu, et~al.
\newblock {LLaVA-OneVision}: Easy visual task transfer.
\newblock \emph{Transactions on Machine Learning Research (TMLR)}, 2025{\natexlab{a}}.

\bibitem[Li et~al.(2024)Li, Wang, He, Li, Wang, Liu, Wang, Xu, Chen, Luo, et~al.]{mvbench}
Kunchang Li, Yali Wang, Yinan He, Yizhuo Li, Yi Wang, Yi Liu, Zun Wang, Jilan Xu, Guo Chen, Ping Luo, et~al.
\newblock {MVBench}: A comprehensive multi-modal video understanding benchmark.
\newblock In \emph{Proceedings of the IEEE/CVF Conference on Computer Vision and Pattern Recognition (CVPR)}, pages 22195--22206, 2024.

\bibitem[Li et~al.(2025{\natexlab{b}})Li, He, Wang, Li, Wang, Luo, Wang, Wang, and Qiao]{videochat}
Kunchang Li, Yinan He, Yi Wang, Yizhuo Li, Wenhai Wang, Ping Luo, Yali Wang, Limin Wang, and Yu Qiao.
\newblock {VideoChat}: Chat-centric video understanding.
\newblock \emph{Science China Information Sciences}, 68\penalty0 (10):\penalty0 200102, 2025{\natexlab{b}}.

\bibitem[Liu et~al.(2025)Liu, Zhu, Shi, Zhang, Lou, Yang, Xi, Cao, Gu, Li, et~al.]{nvila}
Zhijian Liu, Ligeng Zhu, Baifeng Shi, Zhuoyang Zhang, Yuming Lou, Shang Yang, Haocheng Xi, Shiyi Cao, Yuxian Gu, Dacheng Li, et~al.
\newblock {NVILA}: Efficient frontier visual language models.
\newblock In \emph{Proceedings of the IEEE/CVF Conference on Computer Vision and Pattern Recognition (CVPR)}, pages 4122--4134, 2025.

\bibitem[Qian et~al.(2026)Qian, Yu, Wang, Li, Chi, Yang, Ma, and Miao]{swiftvlm}
Chen Qian, Xinran Yu, Xinan Wang, Danyang Li, Guoxuan Chi, Zheng Yang, Qiang Ma, and Xin Miao.
\newblock {SwiftVLM}: Efficient vision-language model inference via cross-layer token bypass.
\newblock In \emph{Advances in Neural Information Processing Systems (NeurIPS)}, 2026.

\bibitem[Qian et~al.(2025)Qian, Ding, Dong, Zhang, Zang, Cao, Lin, and Wang]{dispider}
Rui Qian, Shuangrui Ding, Xiaoyi Dong, Pan Zhang, Yuhang Zang, Yuhang Cao, Dahua Lin, and Jiaqi Wang.
\newblock {Dispider}: Enabling video {LLMs} with active real-time interaction via disentangled perception, decision, and reaction.
\newblock In \emph{Proceedings of the IEEE/CVF Conference on Computer Vision and Pattern Recognition (CVPR)}, pages 24045--24055, 2025.

\bibitem[Shao et~al.(2025{\natexlab{a}})Shao, Tao, Qin, You, Sui, and Wang]{holitom}
Kele Shao, Keda Tao, Can Qin, Haoxuan You, Yang Sui, and Huan Wang.
\newblock {HoliTom}: Holistic token merging for fast video large language models.
\newblock In \emph{Advances in Neural Information Processing Systems (NeurIPS)}, pages 135547--135570, 2025{\natexlab{a}}.

\bibitem[Shao et~al.(2025{\natexlab{b}})Shao, Wang, Yu, Pan, Yang, Wei, Zhang, Mao, Chen, and Yu]{twigvlm}
Zhenwei Shao, Mingyang Wang, Zhou Yu, Wenwen Pan, Yan Yang, Tao Wei, Hongyuan Zhang, Ning Mao, Wei Chen, and Jun Yu.
\newblock Growing a twig to accelerate large vision-language models.
\newblock In \emph{Proceedings of the IEEE/CVF International Conference on Computer Vision (ICCV)}, pages 20064--20074, 2025{\natexlab{b}}.

\bibitem[Shen et~al.(2025{\natexlab{a}})Shen, Gong, He, Zhang, Liu, Zhao, and Ding]{fastvid}
Leqi Shen, Guoqiang Gong, Tao He, Yifeng Zhang, Pengzhang Liu, Sicheng Zhao, and Guiguang Ding.
\newblock {FastVID}: Dynamic density pruning for fast video large language models.
\newblock In \emph{Advances in Neural Information Processing Systems (NeurIPS)}, pages 123553--123581, 2025{\natexlab{a}}.

\bibitem[Shen et~al.(2025{\natexlab{b}})Shen, Xiong, Zhao, Wu, Chen, Zhu, Liu, Xiao, Varadarajan, Bordes, et~al.]{longvu}
Xiaoqian Shen, Yunyang Xiong, Changsheng Zhao, Lemeng Wu, Jun Chen, Chenchen Zhu, Zechun Liu, Fanyi Xiao, Balakrishnan Varadarajan, Florian Bordes, et~al.
\newblock {LongVU}: Spatiotemporal adaptive compression for long video-language understanding.
\newblock In \emph{Proceedings of the International Conference on Machine Learning (ICML)}, pages 54582--54599, 2025{\natexlab{b}}.

\bibitem[Wang et~al.(2025)Wang, Gao, Gu, Pu, Cui, Wei, Liu, Jing, Ye, Shao, et~al.]{internvl3.5}
Weiyun Wang, Zhangwei Gao, Lixin Gu, Hengjun Pu, Long Cui, Xingguang Wei, Zhaoyang Liu, Linglin Jing, Shenglong Ye, Jie Shao, et~al.
\newblock {InternVL3.5}: Advancing open-source multimodal models in versatility, reasoning, and efficiency.
\newblock \emph{arXiv preprint arXiv:2508.18265}, 2025.

\bibitem[Wu et~al.(2024)Wu, Li, Chen, and Li]{longvideobench}
Haoning Wu, Dongxu Li, Bei Chen, and Junnan Li.
\newblock {LongVideoBench}: A benchmark for long-context interleaved video-language understanding.
\newblock In \emph{Advances in Neural Information Processing Systems (NeurIPS)}, pages 28828--28857, 2024.

\bibitem[Xing et~al.(2025)Xing, Huang, Dong, Lu, Zhang, Zang, Cao, He, Wang, Wu, et~al.]{pyramiddrop}
Long Xing, Qidong Huang, Xiaoyi Dong, Jiajie Lu, Pan Zhang, Yuhang Zang, Yuhang Cao, Conghui He, Jiaqi Wang, Feng Wu, et~al.
\newblock Conical visual concentration for efficient large vision-language models.
\newblock In \emph{Proceedings of the IEEE/CVF Conference on Computer Vision and Pattern Recognition (CVPR)}, pages 14593--14603, 2025.

\bibitem[Xu et~al.(2026)Xu, Wang, Luo, and Du]{visiondrop}
Rui Xu, Yunke Wang, Yong Luo, and Bo Du.
\newblock Rethinking visual token reduction in {LVLMs} under cross-modal misalignment.
\newblock In \emph{Proceedings of the AAAI Conference on Artificial Intelligence (AAAI)}, pages 27323--27331, 2026.

\bibitem[Yang et~al.(2026)Yang, Lo, and Liu]{reroute}
Cheng-Yu Yang, Shao-Yuan Lo, and Yu-Lun Liu.
\newblock Reroute, don't remove: Recoverable visual token routing for vision-language models.
\newblock \emph{arXiv preprint arXiv:2606.12412}, 2026.

\bibitem[Yang et~al.(2025)Yang, Chen, Tian, Wang, Li, Yu, and Jia]{visionzip}
Senqiao Yang, Yukang Chen, Zhuotao Tian, Chengyao Wang, Jingyao Li, Bei Yu, and Jiaya Jia.
\newblock {VisionZip}: Longer is better but not necessary in vision language models.
\newblock In \emph{Proceedings of the IEEE/CVF Conference on Computer Vision and Pattern Recognition (CVPR)}, pages 19792--19802, 2025.

\bibitem[Yu et~al.(2026)Yu, Wang, Wang, Huang, Ma, He, Cai, Chen, Huang, Zhao, et~al.]{minicpm}
Tianyu Yu, Zefan Wang, Chongyi Wang, Fuwei Huang, Wenshuo Ma, Zhihui He, Tianchi Cai, Weize Chen, Yuxiang Huang, Ranchi Zhao, et~al.
\newblock {MiniCPM-V} 4.5: Cooking efficient {MLLMs} via architecture, data, and training recipe.
\newblock In \emph{Proceedings of the IEEE/CVF Conference on Computer Vision and Pattern Recognition (CVPR)}, pages 11704--11715, 2026.

\bibitem[Yuan et~al.(2025)Yuan, Zhang, Liu, Chen, Lu, Lin, Zheng, Han, and Sun]{shortv}
Qianhao Yuan, Qingyu Zhang, Yanjiang Liu, Jiawei Chen, Yaojie Lu, Hongyu Lin, Jia Zheng, Xianpei Han, and Le Sun.
\newblock {ShortV}: Efficient multimodal large language models by freezing visual tokens in ineffective layers.
\newblock In \emph{Proceedings of the IEEE/CVF International Conference on Computer Vision (ICCV)}, pages 329--339, 2025.

\bibitem[Zhang et~al.(2023)Zhang, Li, and Bing]{videollama}
Hang Zhang, Xin Li, and Lidong Bing.
\newblock {Video-LLaMA}: An instruction-tuned audio-visual language model for video understanding.
\newblock In \emph{Proceedings of the Conference on Empirical Methods in Natural Language Processing: System Demonstrations (EMNLP)}, pages 543--553, 2023.

\bibitem[Zhang et~al.(2025{\natexlab{a}})Zhang, Li, Zhang, Pu, Cahyono, Hu, Liu, Zhang, Yang, Li, et~al.]{lmmseval}
Kaichen Zhang, Bo Li, Peiyuan Zhang, Fanyi Pu, Joshua~Adrian Cahyono, Kairui Hu, Shuai Liu, Yuanhan Zhang, Jingkang Yang, Chunyuan Li, et~al.
\newblock {LMMs-Eval}: Reality check on the evaluation of large multimodal models.
\newblock In \emph{Findings of the Association for Computational Linguistics: NAACL}, pages 881--916, 2025{\natexlab{a}}.

\bibitem[Zhang et~al.(2026)Zhang, Zhu, Zhang, Chen, Qin, Guo, Ye, Wen, Hou, Jin, et~al.]{gstep}
Mengjie Zhang, Qihui Zhu, Tao Zhang, Shuangwu Chen, Huihuang Qin, Yu Guo, Shenghao Ye, Zijian Wen, Yunpeng Hou, Dong Jin, et~al.
\newblock {GSTEP}: Global spatio-temporal density-driven visual token pruning for efficient video large language models.
\newblock In \emph{Proceedings of the ACM International Conference on Multimedia (ACM MM)}, pages 14577--14586, 2026.

\bibitem[Zhang et~al.(2025{\natexlab{b}})Zhang, Cheng, Lu, Zhang, Zhuo, Cao, Guo, She, and Zhang]{vispruner}
Qizhe Zhang, Aosong Cheng, Ming Lu, Renrui Zhang, Zhiyong Zhuo, Jiajun Cao, Shaobo Guo, Qi She, and Shanghang Zhang.
\newblock Beyond text-visual attention: Exploiting visual cues for effective token pruning in {VLMs}.
\newblock In \emph{Proceedings of the IEEE/CVF International Conference on Computer Vision (ICCV)}, pages 20857--20867, 2025{\natexlab{b}}.

\bibitem[Zhang et~al.(2025{\natexlab{c}})Zhang, Fan, Ma, Zheng, Huang, Cheng, Gudovskiy, Okuno, Nakata, Keutzer, et~al.]{sparsevlm}
Yuan Zhang, Chun-Kai Fan, Junpeng Ma, Wenzhao Zheng, Tao Huang, Kuan Cheng, Denis~A. Gudovskiy, Tomoyuki Okuno, Yohei Nakata, Kurt Keutzer, et~al.
\newblock {SparseVLM}: Visual token sparsification for efficient vision-language model inference.
\newblock In \emph{Proceedings of the International Conference on Machine Learning (ICML)}, pages 74840--74857, 2025{\natexlab{c}}.

\bibitem[Zhang et~al.(2025{\natexlab{d}})Zhang, Wu, Li, Li, Ma, Liu, and Li]{llavavid}
Yuanhan Zhang, Jinming Wu, Wei Li, Bo Li, Zejun Ma, Ziwei Liu, and Chunyuan Li.
\newblock {LLaVA-Video}: Video instruction tuning with synthetic data.
\newblock \emph{Transactions on Machine Learning Research (TMLR)}, 2025{\natexlab{d}}.

\bibitem[Zhou et~al.(2025)Zhou, Shu, Zhao, Wu, Liang, Xiao, Qin, Yang, Xiong, Zhang, et~al.]{mlvu}
Junjie Zhou, Yan Shu, Bo Zhao, Boya Wu, Zhengyang Liang, Shitao Xiao, Minghao Qin, Xi Yang, Yongping Xiong, Bo Zhang, et~al.
\newblock {MLVU}: Benchmarking multi-task long video understanding.
\newblock In \emph{Proceedings of the IEEE/CVF Conference on Computer Vision and Pattern Recognition (CVPR)}, pages 13691--13701, 2025.

\bibitem[Zhu et~al.(2025)Zhu, Wang, Chen, Liu, Ye, Gu, Tian, Duan, Su, Shao, et~al.]{internvl3}
Jinguo Zhu, Weiyun Wang, Zhe Chen, Zhaoyang Liu, Shenglong Ye, Lixin Gu, Hao Tian, Yuchen Duan, Weijie Su, Jie Shao, et~al.
\newblock {InternVL3}: Exploring advanced training and test-time recipes for open-source multimodal models.
\newblock \emph{arXiv preprint arXiv:2504.10479}, 2025.

\end{thebibliography}
}

\clearpage
\maketitlesupplementary

\section{Implementation Details}
\label{sec:supp_impl}

\subsection{Pre-LLM Pool Construction}
\label{sec:supp_pre_llm}
This section details the pool construction procedure introduced in \cref{sec:method_pool}.
Candidate tokens across all frames are ranked by their PU scores (\cref{eq:PU_score}) and filtered by cosine similarity to form a pool of at most $K$ tokens (\cref{alg:pre_llm}).

\begin{algorithm}[t]
\caption{Pre-LLM Pool Construction}
\label{alg:pre_llm}
\begin{algorithmic}[1]
\Require Tokens $X$, target pool size $K$, initial threshold $\tau_0\leq0.99$
\Ensure Selected indices $\mathcal{S}$, $|\mathcal{S}|\leq K$

\State $s \gets \operatorname{PU}(X)$
    \Comment{Eq.~\eqref{eq:PU_score}}
\State $\pi \gets \operatorname{argsort}_{\downarrow}(s)$
\State $\tau \gets \tau_0$
\Loop
    \State $\mathcal{S}\gets\emptyset$
    \For{$i\in\pi$}
        \If{$\max_{j\in\mathcal{S}}
            \operatorname{cos}(\mathbf{x}_i,\mathbf{x}_j)<\tau$}
            \State $\mathcal{S}\gets\mathcal{S}\cup\{i\}$
        \EndIf
        \If{$|\mathcal{S}|=K$}
            \State \textbf{break}
        \EndIf
    \EndFor
    \If{$|\mathcal{S}|=K$ \textbf{or} $\tau=0.99$}
        \State \textbf{break}
    \EndIf
    \State $\tau\gets\min(\tau+0.05,0.99)$
\EndLoop

\State \Return $\mathcal{S}$
\end{algorithmic}
\end{algorithm}

The initial threshold $\tau_0$ is set to $0.8$ for LLaVA-Video and LLaVA-OneVision, and $0.6$ for Qwen2.5-VL.
If fewer than $K$ tokens are selected, we increase $\tau$ by $0.05$ (up to $0.99$) and restart the greedy selection over the full candidate list.
The procedure stops when the pool reaches its target size $K$ or selection with $\tau=0.99$ is complete.
If the pool remains smaller than $K$, we retain it without further token additions and allocate the saved computation, including savings in L0--L2, to additional hot tokens across the HotSwap and Hold stages.

\begin{algorithm}[t]
\caption{Token-Specific Update at One Layer}
\label{alg:cold_update}
\renewcommand{\baselinestretch}{1.25}\selectfont
\begin{algorithmic}[1]
\Require Hot inputs and updates $\{(\mathbf{z}_i,\boldsymbol{\Delta}_i)\}_{i\in\mathcal{H}}$, cold states and inputs $\{(\mathbf{h}_c,\mathbf{z}_c)\}_{c\in\cold}$
\State $\bar{\mathbf{z}}\gets\frac{1}{k_H}\sum_{i}\mathbf{z}_i$, \quad $\bar{\boldsymbol{\Delta}}\gets\frac{1}{k_H}\sum_{i}\boldsymbol{\Delta}_i$
\State $\mathbf{Z}_0\gets[\mathbf{z}_i-\bar{\mathbf{z}}]_{i\in\mathcal{H}}$, \quad $\mathbf{D}_0\gets[\boldsymbol{\Delta}_i-\bar{\boldsymbol{\Delta}}]_{i\in\mathcal{H}}$
\State $\mathbf{G}\gets\mathbf{Z}_0\mathbf{Z}_0^{\top}$, \quad $\lambda\gets\operatorname{tr}(\mathbf{G})/k_H$
\State $\mathbf{Z}_c\gets[\mathbf{z}_c-\bar{\mathbf{z}}]_{c\in\cold}$, \quad $\mathbf{G}_c\gets\mathbf{Z}_c\mathbf{Z}_0^{\top}$
\State Solve $(\mathbf{G}+\lambda\mathbf{I})\mathbf{B}=\mathbf{G}_c^{\top}$ by Cholesky factorization
\State $\mathbf{h}_c\gets\mathbf{h}_c+\bar{\boldsymbol{\Delta}}+(\mathbf{B}^{\top}\mathbf{D}_0)_c$ for all $c\in\cold$
\end{algorithmic}
\end{algorithm}

\subsection{Token-Specific Update}
\label{sec:supp_ridge}
\paragraph{Dual-form computation}
Let $\mathbf{G}=\mathbf{Z}_0\mathbf{Z}_0^\top$, where $\mathbf{Z}_0,\mathbf{D}_0\in\mathbb{R}^{k_H\times d}$ are the centered matrices defined in \cref{eq:ridge_regression}.
The ridge solution can be rewritten in dual form:
\begin{equation}
\begin{aligned}
    \mathbf{W}^{\star}
    &=
    \bigl(\mathbf{Z}_0^\top\mathbf{Z}_0
    +\lambda\mathbf{I}_d\bigr)^{-1}
    \mathbf{Z}_0^\top\mathbf{D}_0 \\
    &=
    \mathbf{Z}_0^\top
    \bigl(\mathbf{G}+\lambda\mathbf{I}_{k_H}\bigr)^{-1}
    \mathbf{D}_0,
\end{aligned}
\label{eq:supp_dual}
\end{equation}
Substituting \cref{eq:supp_dual} into \cref{eq:cold_token_update} yields the update of a cold token $c$:
\begin{equation}
    \mathbf{h}'_c = \mathbf{h}_c + \bar{\boldsymbol{\Delta}} + \mathbf{D}_0^{\top}\bigl(\mathbf{G}+\lambda\mathbf{I}_{k_H}\bigr)^{-1}\mathbf{Z}_0\left(\mathbf{z}_c-\bar{\mathbf{z}}\right).
    \label{eq:supp_dual_update}
\end{equation}
Since $k_H < d$, we solve the $k_H\times k_H$ linear system by Cholesky factorization without forming the $d\times d$ matrix $\mathbf{W}^{\star}$ (\Cref{alg:cold_update}).
\Cref{eq:supp_dual_update} also shows that the token-specific correction depends on a cold input only through its inner products with the centered hot inputs, $\mathbf{Z}_0(\mathbf{z}_c-\bar{\mathbf{z}})$.

\paragraph{Regularization strength}
Let $\sigma_1^2,\dots,\sigma_{k_H}^2$ denote the eigenvalues of $\mathbf{G}$.
Along each principal direction of the centered hot inputs with $\sigma_j^2>0$, ridge regression shrinks the corresponding least-squares coefficient by a factor of
$\sigma_j^2/(\sigma_j^2+\lambda)$.
We use $\lambda=\lambda_0$, where
\begin{equation}
    \lambda_0=\frac{1}{k_H}\operatorname{tr}(\mathbf{G})=\frac{1}{k_H}\sum_{i\in\mathcal{H}}\|\mathbf{z}_i-\bar{\mathbf{z}}\|_2^2
    \label{eq:supp_lambda}
\end{equation}
is the mean eigenvalue of $\mathbf{G}$.
Coefficients along directions with larger eigenvalues are shrunk less.
Stronger regularization is applied to directions with smaller eigenvalues, which are less constrained by the hot inputs.
Because uniform input scaling changes both the eigenvalues of $\mathbf{G}$ and $\lambda_0$ by the same factor, the shrinkage factors remain unchanged.
We apply the same rule to all models, layers, and budgets; scaling the penalty from $0.2\lambda_0$ to $5\lambda_0$ changes average accuracy by at most 0.32 points (\cref{fig:supp_sens}).

\subsection{FLOPs Computation}
\label{sec:supp_flops}
We count LLM prefill FLOPs on visual tokens, excluding the vision encoder and the text prompt tokens, with one multiply-accumulate counted as two FLOPs. For the 7B LLM ($L{=}28$, $d{=}3584$, $m{=}18944$, and $g{=}7$ query heads per key-value head), processing $n$ visual tokens in one layer costs $F(n) = 4nd^2(1+1/g) + 4n^2d + 6ndm$, and the dense model with $N$ visual tokens costs $L\,F(N)$.
In \ours, cold tokens compute only their key and value projections. With $s_\ell$ visual tokens and $h_\ell$ hot tokens at layer $\ell$, the layer cost is
\begin{equation}
  F_\ell = 4h_\ell d^2 + \frac{4 s_\ell d^2}{g} + 4 h_\ell s_\ell d + 6 h_\ell d m ,
\end{equation}
and each update layer adds $2h_\ell^2 d + 4|\cold_\ell|\,h_\ell d$ FLOPs for the Gram matrix, the cross-Gram matrix, and the prediction. The Cholesky factorization and triangular solves, $O(h_\ell^3 + h_\ell^2|\cold_\ell|)$, are negligible and not counted.
Baseline FLOPs are counted in the same way from the tokens retained in each layer, including the in-LLM steps of HoliTom, FlashVID, and Du~\etal. Following prior work~\cite{fastv,holitom,flashvid,kitoke,du}, pre-LLM token selection is not counted for any method.

\subsection{Similarity Threshold for Qwen2.5-VL}
\label{sec:supp_tokensim}
The pre-LLM pool discards a candidate token if its cosine similarity to an already selected token is at least $\tau$. \Cref{tab:supp_tokensim} reports the mean pairwise cosine similarity among the $C$ visual tokens with the largest norms in each video, where $C$ is the pool size at the 3\% budget. Because Qwen2.5-VL tokens are about half as similar to one another as those of the two LLaVA models (0.26 vs.\ 0.47--0.52), $\tau{=}0.8$ removes almost no tokens for this model. We therefore set $\tau{=}0.6$ for Qwen2.5-VL and keep all other hyperparameters, including the layer schedule and the hot token ratio, identical across the three models.

\subsection{Ablation Settings}
\label{sec:supp_abl}
To compare in-LLM compression strategies within the same pre-LLM pool, we replace our hot/cold in-LLM stage with FastV, SparseVLM, and PyramidDrop and adjust their settings to closely match our FLOPs (\cref{tab:abl_inllm}).
FastV prunes after layer 1, keeping 13\%/16\% of the pool at the 1\%/3\% budgets.
SparseVLM prunes at layers 2, 6, and 15 with token recycling.
PyramidDrop prunes after layers 1, 6, and 13 with $\lambda=0.36/0.41$, since its default layers 6, 13, and 20 cannot reach these budgets even with our pre-LLM pool.

To assess the benefit of token-specific updates, we compare them with no update and group-shared updates while keeping K/V access and re-selection unchanged (\cref{tab:abl_update}).
The group-shared variant partitions cold tokens into 16 groups at each layer using cosine $k$-means on their hidden states.
Each group mean is processed through the decoder layer, and the resulting state change is applied to every cold token in that group, while each token retains its own keys and values. The additional computation for the 16 group representatives is excluded from the reported FLOPs, favoring the group-shared variant.

  \begin{table}[t]
  \centering
  \footnotesize
  \begin{tabular}{l|cc}
  \toprule
  Model & Range over benchmarks & All \\
  \midrule
  LLaVA-Video-7B & 0.479--0.562 & 0.517 \\
  LLaVA-OneVision-7B & 0.458--0.514 & 0.474 \\
  Qwen2.5-VL-7B & 0.239--0.281 & 0.256 \\
  \bottomrule
  \end{tabular}
  \caption{\textbf{Similarity between visual tokens.} Mean pairwise cosine similarity among the $C$ visual tokens with the largest norms in each video ($C$: pool size at the 3\% budget),
  median over 136 videos per model and benchmark. Range: lowest and highest values over the six evaluation sets.}
  \label{tab:supp_tokensim}
  \end{table}
\section{Additional Results}
\label{sec:supp_results}
\begin{table}[t]
\centering
\footnotesize
\setlength{\tabcolsep}{3pt}
\resizebox{\columnwidth}{!}{%
\begin{tabular}{l|cccccc|cc}
\toprule
\multirow{2}{*}{In-LLM stage} & \multicolumn{4}{c}{1\%} & \multicolumn{2}{c|}{Avg. (1\%)} & \multicolumn{2}{c}{Avg. (3\%)} \\
 & MVB & MLVU & VMME & LVB & Score & \% & Score & \% \\
\midrule
FastV~\cite{fastv} & 41.15 & 48.62 & 44.07 & 43.61 & 44.36 & 70.0\% & 47.18 & 74.4\% \\
SparseVLM~\cite{sparsevlm} & 42.98 & 54.32 & 49.44 & 45.18 & 47.98 & 75.7\% & 51.21 & 80.8\% \\
PyramidDrop~\cite{pyramiddrop} & 41.83 & 51.43 & 46.41 & 44.88 & 46.13 & 72.8\% & 51.19 & 80.8\% \\
\rowcolor{oursrow} \textbf{\ours (Ours)} & \textbf{51.62} & \textbf{62.88} & \textbf{55.85} & \textbf{51.68} & \textbf{55.51} & \textbf{87.6\%} & \textbf{59.08} & \textbf{93.2\%} \\
\bottomrule
\end{tabular}}
\caption{\textbf{In-LLM stage with our pre-LLM pool} (LLaVA-Video-7B). All rows use our pool at matched FLOPs, and only the in-LLM stage is replaced.}
\label{tab:abl_inllm}
\end{table}

\subsection{Results on LLaVA-OneVision}
\label{sec:supp_ov}
\begin{table*}[!t]
\centering
\small
\setlength{\tabcolsep}{9pt}
\begin{tabular}{c|c|cccc|cc}
\toprule
Prefill FLOPs & \multirow{2}{*}{Method} & \multicolumn{4}{c|}{Benchmark} & \multicolumn{2}{c}{Average} \\
ratio & & MVBench & MLVU & VideoMME & LVB & Score & \% \\
\midrule
100\% & Dense & 57.85 & 64.81 & 58.48 & 55.87 & 59.25 & 100\% \\
\midrule
\multirow{7}{*}{10\%} & VisionZip~\cite{visionzip}$^\ddagger$ & 52.02 & 60.58 & 53.78 & 50.04 & 54.11 & 91.3\% \\
 & FastVID~\cite{fastvid}$^\ddagger$ & 55.40 & 62.47 & 56.78 & 55.95 & 57.65 & 97.3\% \\
 & HoliTom~\cite{holitom} & \textbf{56.02} & 62.65 & 56.96 & 55.87 & 57.88 & 97.7\% \\
 & FlashVID~\cite{flashvid}$^\ddagger$ & 55.77 & \underline{63.71} & \textbf{57.48} & 54.82 & \underline{57.95} & \underline{97.8\%} \\
 & Du~\etal~\cite{du} & 54.80 & \underline{63.71} & 56.81 & 55.87 & 57.80 & 97.5\% \\
 & KiToke~\cite{kitoke} & 55.50 & 62.70 & 55.96 & \underline{56.03} & 57.55 & 97.1\% \\
\rowcolor{oursrow} \cellcolor{white} & \textbf{\ours (Ours)} & \underline{55.90} & \textbf{64.35} & \underline{57.26} & \textbf{56.99} & \textbf{58.63} & \textbf{98.9\%} \\
\midrule
\multirow{7}{*}{5\%} & VisionZip$^\ddagger$ & 45.15 & 56.39 & 49.15 & 46.52 & 49.30 & 83.2\% \\
 & FastVID$^\ddagger$ & 53.05 & 61.32 & 54.74 & 53.48 & 55.65 & 93.9\% \\
 & HoliTom & \underline{54.45} & 60.81 & 56.22 & 53.93 & 56.35 & 95.1\% \\
 & FlashVID$^\ddagger$ & 52.67 & 61.64 & 55.74 & 53.03 & 55.77 & 94.1\% \\
 & Du~\etal & 53.08 & 61.82 & \underline{56.37} & \underline{55.35} & \underline{56.66} & \underline{95.6\%} \\
 & KiToke & 53.69 & \underline{62.05} & 54.65 & 55.17 & 56.39 & 95.2\% \\
\rowcolor{oursrow} \cellcolor{white} & \textbf{\ours (Ours)} & \textbf{54.65} & \textbf{62.28} & \textbf{56.89} & \textbf{55.50} & \textbf{57.33} & \textbf{96.8\%} \\
\midrule
\multirow{7}{*}{3\%} & VisionZip$^\ddagger$ & 41.33 & 54.00 & 46.44 & 44.65 & 46.60 & 78.7\% \\
 & FastVID$^\ddagger$ & 50.05 & 58.92 & 53.74 & 51.23 & 53.48 & 90.3\% \\
 & HoliTom & 52.27 & 59.57 & 53.52 & 52.06 & 54.36 & 91.7\% \\
 & FlashVID$^\ddagger$ & 49.27 & 59.57 & 52.15 & 50.26 & 52.81 & 89.1\% \\
 & Du~\etal & 52.30 & 60.67 & \underline{55.56} & 52.28 & \underline{55.20} & \underline{93.2\%} \\
 & KiToke & \underline{52.48} & \underline{61.16} & 52.87 & \underline{54.20} & 55.18 & 93.1\% \\
\rowcolor{oursrow} \cellcolor{white} & \textbf{\ours (Ours)} & \textbf{53.23} & \textbf{61.18} & \textbf{55.96} & \textbf{54.75} & \textbf{56.28} & \textbf{95.0\%} \\
\midrule
\multirow{7}{*}{1\%} & VisionZip$^\ddagger$ & 39.95 & 52.58 & 44.04 & 44.65 & 45.31 & 76.5\% \\
 & FastVID$^\ddagger$ & 45.05 & 52.58 & 47.00 & 45.32 & 47.49 & 80.1\% \\
 & HoliTom & 46.00 & 54.65 & 47.15 & 45.70 & 48.37 & 81.6\% \\
 & FlashVID$^\ddagger$ & 42.42 & 54.00 & 46.85 & 45.70 & 47.24 & 79.7\% \\
 & Du~\etal & 46.98 & 55.01 & 48.96 & 46.75 & 49.42 & 83.4\% \\
 & KiToke & \underline{48.72} & \underline{56.62} & \underline{49.63} & \underline{49.45} & \underline{51.11} & \underline{86.3\%} \\
\rowcolor{oursrow} \cellcolor{white} & \textbf{\ours (Ours)} & \textbf{51.70} & \textbf{59.80} & \textbf{51.89} & \textbf{51.38} & \textbf{53.69} & \textbf{90.6\%} \\
\midrule
\multirow{5}{*}{0.5\%} & FastVID$^\ddagger$ & 40.42 & 50.78 & 44.22 & 43.01 & 44.61 & 75.3\% \\
 & HoliTom & 42.00 & 52.02 & 45.63 & 44.13 & 45.95 & 77.5\% \\
 & Du~\etal & 42.50 & 52.58 & 45.63 & 46.15 & 46.71 & 78.8\% \\
 & KiToke & \underline{45.89} & \underline{53.31} & \underline{47.03} & \underline{46.57} & \underline{48.20} & \underline{81.3\%} \\
\rowcolor{oursrow} \cellcolor{white} & \textbf{\ours (Ours)} & \textbf{49.02} & \textbf{58.51} & \textbf{49.96} & \textbf{50.04} & \textbf{51.88} & \textbf{87.6\%} \\
\bottomrule
\end{tabular}
\caption{\textbf{Comparison with training-free token compression methods on LLaVA-OneVision-7B.} \textbf{Bold} and \underline{underlined} denote the best and second-best results under each prefill FLOPs ratio. $^\ddagger$These methods set their budget per frame in their official settings, so we use the closest available setting; their FLOPs range from 3\% below to 36\% above ours. The FLOPs of all other baselines differ from ours by at most 2.4\%.}
\label{tab:ov}
\end{table*}

\Cref{tab:ov} reports results on LLaVA-OneVision-7B with the same configuration as LLaVA-Video-7B.
We additionally evaluate a 0.5\% budget, where \ours halves the pool of the 1\% setting, and compare it with FastVID, HoliTom, Du~\etal, and KiToke.
LLaVA-OneVision-7B loses less accuracy under compression than the other two models: at 1\%, the strongest baseline retains 86.3\% of dense accuracy, compared with about 81--82\% on the other two models.
While all baselines except VisionZip retain at least 89\% of dense accuracy at 3\% and above, the margin of \ours widens at 1\% and below.
At 0.5\%, \ours outperforms every baseline at 1\% while using half their FLOPs.
This follows the trend on the other models: under tight budgets, the baselines must shrink the pre-LLM pool, whereas \ours keeps a larger pool by fully computing only the hot tokens.

\subsection{Comparison in Original Pipelines}
\label{sec:supp_inllm}
\begin{table}[t]
\centering
\footnotesize
\setlength{\tabcolsep}{9pt}
\begin{tabular}{c|l|c}
\toprule
Budget & Method & Avg. \\
\midrule
47.4--51.9\% & FastV~\cite{fastv} (default) & 61.93 \\
43.3--45.9\% & PyramidDrop~\cite{pyramiddrop} (default) & 61.26 \\
40.0--40.2\% & ShortV~\cite{shortv} (default) & 60.21 \\
\midrule
\multirow{5}{*}{10\%} & FastV~\cite{fastv} & 49.78 \\
 & SparseVLM~\cite{sparsevlm} & 54.46 \\
 & Reroute~\cite{reroute} & 50.41 \\
 & SwiftVLM~\cite{swiftvlm}$^\dagger$ & 51.52 \\
\rowcolor{oursrow} \cellcolor{white} & \textbf{\ours (Ours)} & \textbf{60.69} \\
\midrule
7.5\% & Reroute~\cite{reroute} & 43.89 \\
\midrule
\multirow{3}{*}{5\%} & FastV~\cite{fastv} & 50.58 \\
 & SparseVLM~\cite{sparsevlm} & 52.77 \\
\rowcolor{oursrow} \cellcolor{white} & \textbf{\ours (Ours)} & \textbf{60.19} \\
\bottomrule
\end{tabular}
\caption{\textbf{In-LLM and token skipping methods in their original pipelines} (LLaVA-Video-7B). Budget: prefill FLOPs relative to the dense model; for the default setting of each method (top rows), the range over the six evaluation sets. Bold: best within each budget. $^\dagger$Our reimplementation.}
\label{tab:supp_inllm}
\end{table}

\Cref{tab:supp_inllm} compares \ours with in-LLM compression and token skipping methods without additional pre-LLM compression.
Processing the uncompressed visual sequence before pruning or routing imposes a FLOPs lower bound of 7.1\% for Reroute and SwiftVLM and 3.6\% for FastV and SparseVLM under the evaluated configurations, so these methods cannot reach the 1\% and 3\% budgets.

At their default settings, FastV prunes 50\% of visual tokens after layer 1, PyramidDrop prunes after layers 6, 13, and 20 with $\lambda=0.5$, and ShortV freezes visual tokens in 17 of the 28 layers selected by its layer-contribution calibration.
Despite using about four to five times the FLOPs of \ours at the 10\% budget, these methods exceed its accuracy by at most 1.3 percentage points.

For comparisons at lower budgets, we adjust the pruning settings.
FastV removes 95.9\% of visual tokens after layer 1 at the 10\% budget and approximately 97.0\% after layer 0 at the 5\% budget.
SparseVLM prunes at layers 1, 6, and 15 for the 10\% budget, moving the first pruning step to layer 0 for the 5\% budget.
Reroute uses routing layers 2, 6, 13, and 20, with keep ratios proportional to $1{:}1{:}\tfrac{1}{2}{:}\tfrac{1}{4}$.
SwiftVLM prunes at layers 2, 11, and 15 and merges skipped tokens.
We reimplement SwiftVLM following its paper, as no official implementation is available.

\subsection{Latency on B200}
\label{sec:supp_latency_B200}
  \begin{figure}[t]
      \centering
      \includegraphics[width=\columnwidth]{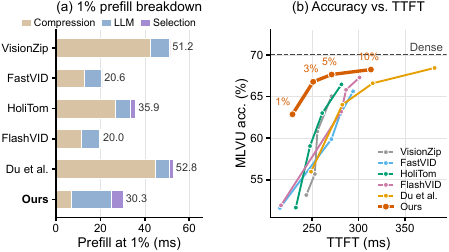}
      \caption{\textbf{Inference efficiency comparison on B200.} All methods are evaluated on MLVU with LLaVA-Video-7B on an NVIDIA B200 with CUDA graphs.
      \textbf{(a)} Prefill latency breakdown at the 1\% budget: pre-LLM compression, LLM computation, and in-LLM token selection.
      \textbf{(b)} Accuracy vs.\ TTFT. Each line connects the 1\%, 3\%, 5\%, and 10\% prefill FLOPs budgets of one method.}
      \label{fig:supp_pareto_b200}
  \end{figure}
\begin{table}[t]
\centering
\small
\setlength{\tabcolsep}{6pt}
\resizebox{\columnwidth}{!}{%
\begin{tabular}{l|cc|c}
\toprule
Method & Prefill & TTFT & Score \\
\midrule
Dense & 247.3 & 546.8 & 70.10 \\
\midrule
VisionZip & 51.2 (4.8$\times$) & 243.7 (2.24$\times$) & 53.17 \\
FastVID & 20.6 (12.0$\times$) & 215.2 (2.54$\times$) & 51.61 \\
HoliTom & 35.9 (6.9$\times$) & 232.4 (2.35$\times$) & 51.66 \\
FlashVID & 20.0 (12.4$\times$) & 216.4 (2.53$\times$) & 51.93 \\
Du~\etal & 52.8 (4.7$\times$) & 248.8 (2.20$\times$) & 55.98 \\
\rowcolor{oursrow} \textbf{\ours (Ours)} & 30.3 (8.2$\times$) & 228.8 (2.39$\times$) & \textbf{62.88} \\
\bottomrule
\end{tabular}}
\caption{\textbf{Latency on B200 at a 1\% prefill FLOPs ratio.} LLaVA-Video-7B is evaluated on MLVU on an NVIDIA B200 with CUDA graphs. Prefill and TTFT are reported in ms, with speedups over the dense model in parentheses. Score denotes MLVU accuracy.}
\label{tab:supp_latency_b200}
\end{table}

We repeat the latency measurement on an NVIDIA B200 with CUDA graphs, using the same 108 MLVU questions as on the RTX 4090 (\cref{tab:supp_latency_b200,fig:supp_pareto_b200}).
Compared with the RTX 4090 in eager mode, every method obtains a smaller prefill speedup over the dense model (8.2$\times$ vs.\ 29.2$\times$ for \ours).
\ours spends more time in the LLM layers than the baselines, while maintaining the lowest compression overhead.
At the 1\% budget, \ours achieves a similar TTFT with higher accuracy; the baselines require at least 13.8\% higher TTFT to match its accuracy (\cref{fig:supp_pareto_b200}(b)).

\subsection{Pre-LLM Pool Ablation}
\label{sec:supp_pool}
\Cref{tab:supp_pool} changes only the pool selection while keeping the in-LLM procedure fixed. The PU score outperforms both random selection and the vision-encoder attention used by prior pre-LLM methods, and turning off similarity filtering lowers accuracy at both budgets.

\subsection{Sensitivity Analysis}
\label{sec:supp_sens}
\begin{figure*}[t]
  \centering
  \includegraphics[width=\textwidth]{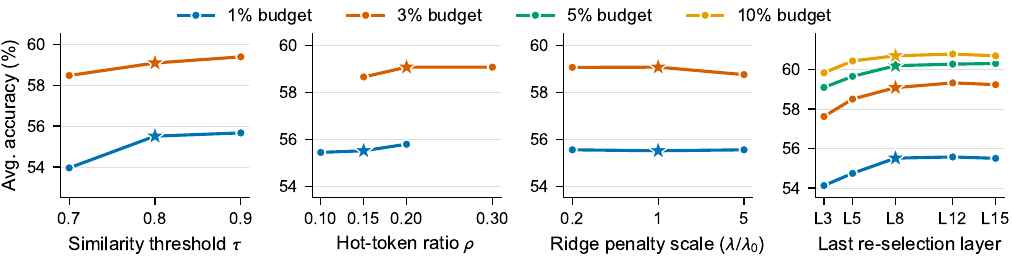}
  \caption{\textbf{Sensitivity to hyperparameters} (LLaVA-Video-7B). Each panel varies one setting while keeping the FLOPs of each budget fixed, and reports the four-benchmark average accuracy. $\star$ marks the default setting of each budget, and $\lambda_0$ is the default ridge penalty (\cref{eq:supp_lambda}).}
  \label{fig:supp_sens}
  \end{figure*}

We assess the sensitivity of \ours to the initial similarity threshold, hot-token ratio $\rho$, ridge penalty, and last re-selection layer at matched FLOPs (\cref{fig:supp_sens}).
Increasing the initial similarity threshold from 0.8 to 0.9 changes accuracy by at most 0.30 points, while decreasing it to 0.7 reduces accuracy by up to 1.55 points at the 1\% budget.
Varying $\rho$ within 0.10--0.20 at the 1\% budget and 0.15--0.30 at the 3\% budget changes accuracy by at most 0.42 points.
Similarly, varying the ridge penalty from $0.2\lambda_0$ to $5\lambda_0$ changes accuracy by at most 0.32 points.
Re-selection depth is examined further in \cref{sec:supp_schedule}.
All configurations shown in \cref{fig:supp_sens}, except ending re-selection at L3 at the 10\% budget, outperform the strongest baseline at matched FLOPs, indicating that the gains persist across a range of settings rather than depending on precise hyperparameter tuning.

\begin{table}[t]
\centering
\footnotesize
\setlength{\tabcolsep}{3pt}
\resizebox{\columnwidth}{!}{%
\begin{tabular}{lc|cc|cc}
\toprule
\multirow{2}{*}{Selection} & \multirow{2}{*}{Sim. filter} & \multicolumn{2}{c|}{Avg. (1\%)} & \multicolumn{2}{c}{Avg. (3\%)} \\
 & & Score & \% & Score & \% \\
\midrule
\textbf{PU score} & \checkmark & \textbf{55.51} & \textbf{87.6\%} & \textbf{59.08} & \textbf{93.2\%} \\
PU score & & 54.82 & 86.5\% & 58.53 & 92.3\% \\
Encoder attn. & \checkmark & 54.66 & 86.2\% & 58.30 & 92.0\% \\
Random & & 53.02 & 83.6\% & 57.43 & 90.6\% \\
\multicolumn{2}{l|}{Random per spatial cell} & 53.32 & 84.1\% & 57.68 & 91.0\% \\
\bottomrule
\end{tabular}}
\caption{\textbf{Pre-LLM pool} (LLaVA-Video-7B). Only the pool selection changes; the in-LLM stage is identical. PU score is \cref{eq:PU_score} (\ours). Encoder attn. ranks tokens by the attention each patch receives in the last vision-encoder layer that produces the LLM input features, averaged over heads and queries and pooled like the features. Sim. filter: cosine-similarity filtering (\cref{eq:cosine similarity}).}
\label{tab:supp_pool}
\end{table}

\subsection{Stage Schedule}
\label{sec:supp_schedule}
\paragraph{Re-selection across decoder layers}
The fraction of tokens selected as hot for the first time decreases with depth and remains small beyond L8 (\cref{fig:method_effects}(b)).
Extending re-selection beyond L8 changes accuracy by at most 0.24 points (\cref{fig:supp_sens}), whereas fixing the hot/cold sets after the initial selection at L3 lowers accuracy by 1.39/1.46 points at the 1\%/3\% budgets (\cref{tab:components}). 
These results support re-selection through L8, followed by the Hold stage, which maintains K/V access and the respective hot/cold updates without further selection overhead.

\begin{table}[t]
\centering
\footnotesize
\setlength{\tabcolsep}{4pt}
\resizebox{\columnwidth}{!}{%
\begin{tabular}{c|c|ccccc|c}
\toprule
Drop layer & FLOPs & MVB & MLVU & VMME & LVB & Avg. & Changed \\
\midrule
12 & $-$12\% & 45.20 & 55.38 & 50.07 & 44.58 & 48.81 & 22.0\% \\
\rowcolor{oursrow} \textbf{16 (Ours)} & -- & 51.62 & 62.88 & 55.85 & 51.68 & 55.51 & 2.8\% \\
20 & $+$12\% & 52.28 & 63.16 & 55.81 & 51.53 & 55.69 & 1.1\% \\
None (L27) & $+$33\% & 52.35 & 63.39 & 55.78 & 51.68 & 55.80 & -- \\
\bottomrule
\end{tabular}}
\caption{\textbf{Drop layer} (LLaVA-Video-7B, 1\% setting). FLOPs are relative to \ours. Changed: fraction of questions whose answer differs from None, in which the Hold stage is extended to the last layer instead of dropping visual tokens (3,074 questions from MLVU and VideoMME short).}
\label{tab:supp_exit}
\end{table}

\begin{table}[t]
\centering
\footnotesize
\setlength{\tabcolsep}{4pt}
\resizebox{\columnwidth}{!}{%
\begin{tabular}{c|l|ccccc}
\toprule
FLOPs & Method & MVB & MLVU & VMME & LVB & Avg. \\
\midrule
\rowcolor{oursrow} \cellcolor{white}\multirow{3}{*}{1\%} & \textbf{\ours (Ours)} & 51.62 & 62.88 & 55.85 & 51.68 & \textbf{55.51} \\
 & \ours without Drop & 51.15 & 62.42 & 54.19 & 50.41 & 54.54 \\
 & KiToke~\cite{kitoke} & 47.91 & 57.76 & 51.56 & 49.68 & 51.73 \\
\midrule
\rowcolor{oursrow} \cellcolor{white}\multirow{3}{*}{3\%} & \textbf{\ours (Ours)} & 54.12 & 66.79 & 60.52 & 54.90 & \textbf{59.08} \\
 & \ours without Drop & 54.00 & 66.38 & 59.52 & 54.38 & 58.57 \\
 & KiToke~\cite{kitoke} & 52.60 & 63.82 & 56.64 & 53.73 & 56.70 \\
\bottomrule
\end{tabular}}
\caption{\textbf{\ours without the Drop stage at matched FLOPs} (LLaVA-Video-7B). Without the Drop stage, visual tokens stay in all later layers, and the pool is reduced to match the FLOPs of \ours; the resulting FLOPs are 0.0--1.4\% lower on every benchmark. KiToke is the most accurate baseline at both budgets (\cref{tab:main}).}
\label{tab:supp_exit_flops}
\end{table}

\paragraph{Accuracy and cost of visual-token removal}
\Cref{tab:supp_exit} compares visual-token removal at different depths while keeping the preceding stages unchanged. Removing visual tokens at L12 reduces FLOPs by 12\% relative to the default L16 boundary but lowers average accuracy from 55.51 to 48.81. 
Delaying removal to L20 or retaining visual tokens through L27 increases FLOPs by 12\% and 33\%, respectively, while improving accuracy only to 55.69 and 55.80. 
This comparison supports L16 as a boundary beyond which further visual-token processing provides little accuracy gain despite substantial additional computation.
The Changed column reports the fraction of predictions that differ from retaining visual tokens through L27.

\paragraph{Effect of the Drop stage under a fixed compute budget}
To evaluate the effect of the Drop stage at matched FLOPs, we remove the Drop stage and compensate for the additional visual-token computation by reducing the pre-LLM pool (\cref{tab:supp_exit_flops}).
This yields average accuracies of 54.54 and 58.57 at the 1\% and 3\% budgets, compared with 55.51 and 59.08 for the default and 51.73 and 56.70 for KiToke.
At matched FLOPs, retaining visual tokens in later layers therefore does not compensate for the smaller initial pool.

\section{More Visualizations}
\label{sec:supp_vis}
\begin{figure*}[t]
  \centering
  \includegraphics[width=0.9\textwidth]{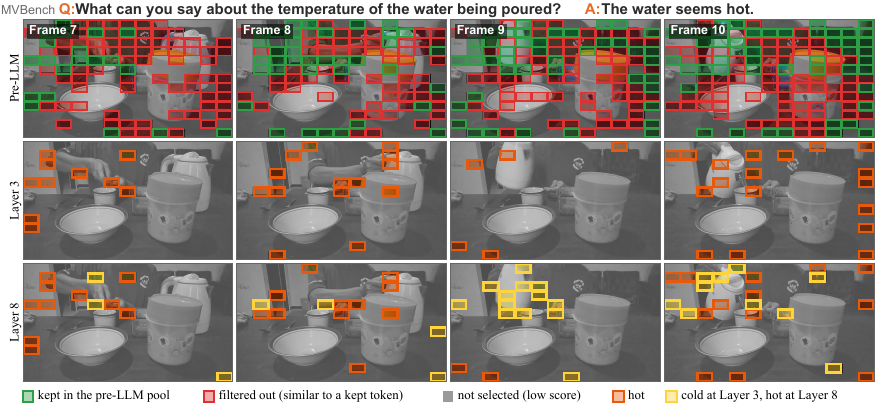}
  \caption{\textbf{Token states across stages} (LLaVA-Video-7B, MVBench, 5\% budget). For the question (Q) and ground-truth answer (A), rows show the pre-LLM pool and the hot tokens at L3 and L8. All visual tokens are removed after L16 (Drop).}
  \label{fig:supp_stages}
  \vspace{1.5em}
  \includegraphics[width=0.9\textwidth]{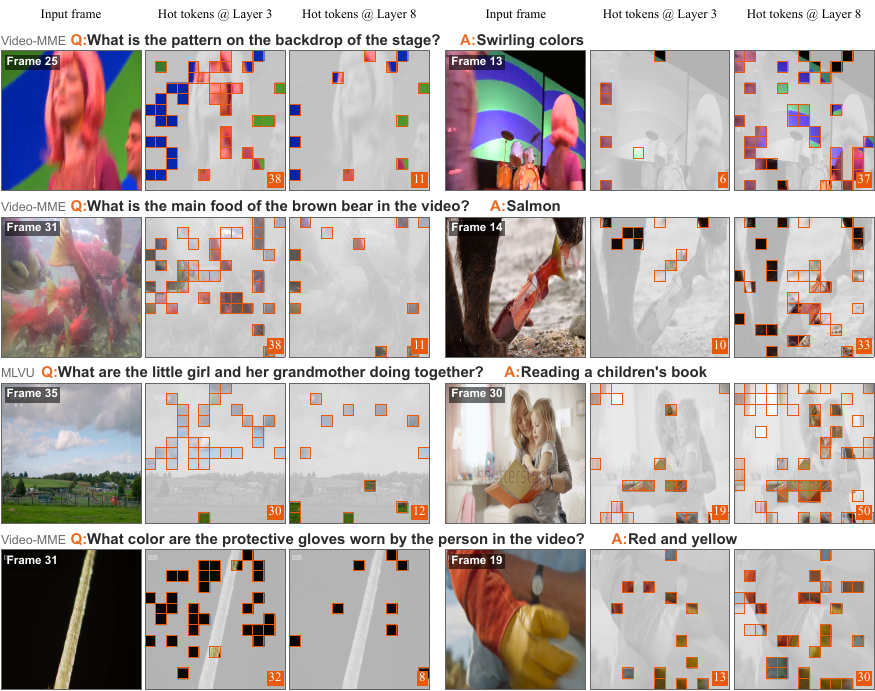}
  \caption{\textbf{Re-selection across frames} (LLaVA-Video-7B, 5\% budget). For each question (Q) and ground-truth answer (A), we show two frames of the same video, not in temporal order: the left frame loses hot tokens from L3 to L8, and the right frame, which shows the content relevant to the answer, gains them. Orange boxes mark hot tokens, and the number in each panel is the number of hot tokens in that frame.}
  \label{fig:supp_qual}
\end{figure*}

\paragraph{Token states across stages}
\Cref{fig:supp_stages} illustrates token selection across stages for four video frames at the 5\% budget.
Pre-LLM compression constructs the pool by filtering similar features and selecting tokens with higher PU scores, excluding many tokens from the static background.
Within this pool, the hot-token set changes across layers, allowing initially cold tokens to undergo attention and FFN computation.
In Frame 9, for example, several tokens around the kettle and cup are cold at L3 but become hot by L8 as water is poured, illustrating how re-selection revisits visual evidence overlooked by the initial selection.

\paragraph{Re-selection across frames}
\Cref{fig:supp_qual} illustrates how re-selection changes the allocation of hot tokens across frames in four examples at the 5\% budget.
Each example pairs a frame that loses hot tokens between L3 and L8 with one that gains them.
While the total hot-token count remains fixed, computation shifts toward frames showing question-relevant content, such as the swirling stage backdrop, the bear holding a salmon, and the book being read.
\ours answers all five questions in \cref{fig:supp_stages,fig:supp_qual} correctly at the 1\%, 3\%, and 5\% budgets.

\end{document}